%% file: prefertripplan.tex
\documentclass[11pt,a4paper]{article}
\usepackage{times,latexsym}
\usepackage{url}
\usepackage{xurl} %
\usepackage[T1]{fontenc}

\usepackage[acceptedWithA]{tacl2021v1}

\usepackage{xspace,mfirstuc,tabulary}

\newif\iftaclinstructions
\taclinstructionsfalse %
\iftaclinstructions
\renewcommand{\confidential}{}
\renewcommand{\anonsubtext}{(No author info supplied here, for consistency with
TACL-submission anonymization requirements)}
\newcommand{\instr}
\fi

\iftaclpubformat %

\else

\fi

\usepackage{booktabs}       %
\usepackage{amsfonts}       %

\usepackage{enumitem}
\usepackage{adjustbox}
\usepackage{longtable}
\usepackage{placeins}
\usepackage{needspace}
\usepackage{multirow}
\usepackage{amsmath}

\usepackage{tikz}
\usetikzlibrary{calc}
\usetikzlibrary{shapes.geometric}
\usetikzlibrary{patterns}
\usetikzlibrary{shapes.symbols}
\usetikzlibrary{arrows.meta}
\usetikzlibrary{positioning}
\usetikzlibrary{fit}
\usetikzlibrary{backgrounds}
\usepackage[dvipsnames]{xcolor}   %
\usepackage{colortbl}             %
\definecolor{bandgrey}{gray}{0.93}
\usepackage{subcaption}
\newlength{\customwidth}
\newcommand{\pmark}{$\checkmark$\kern-1.5ex\raisebox{.4ex}{\rotatebox[origin=c]{125}{\scalebox{1.6}[1]{--}}}}
\newcommand{\ourbenchmark}{\textsc{PreferTripPlan}}

\usepackage{listings}
\usepackage[most]{tcolorbox}
\usepackage{algorithm}
\usepackage[noend]{algpseudocode}
\lstdefinestyle{promptstyle}{
  basicstyle=\ttfamily\scriptsize,
  breaklines=true,
  breakindent=0pt,
  breakatwhitespace=false,
  columns=fullflexible,
  keepspaces=true,
  showstringspaces=false,
  upquote=true,
  literate={`}{{\textasciigrave}}1 {'}{{\textquotesingle}}1
    {—}{{\textemdash}}1 {–}{{\textendash}}1 {…}{{\ldots}}1
    {←}{{$\leftarrow$}}1 {→}{{$\rightarrow$}}1 {↔}{{$\leftrightarrow$}}1
    {∈}{{$\in$}}1 {∉}{{$\notin$}}1 {≤}{{$\leq$}}1 {≥}{{$\geq$}}1
    {≻}{{$\succ$}}1,
  aboveskip=0pt, belowskip=0pt,
  xleftmargin=0pt, framexleftmargin=0pt,
}
\DeclareCaptionType[fileext=lop]{prompt}[Prompt][List of Prompts]
\newtcolorbox{promptbox}[2]{%
  enhanced, breakable,
  arc=1.6mm, outer arc=1.6mm,          %
  colback=black!2, colframe=black!45, boxrule=0.5pt,
  left=2mm, right=2mm, top=1.2mm, bottom=1.2mm,
  fonttitle=\small\bfseries, coltitle=black,
  colbacktitle=black!18,               %
  titlerule=0pt, toptitle=0.8mm, bottomtitle=0.8mm,
  title={#1}, label={#2},
}

\newcommand{\inlinelogo}[3]{\raisebox{-#2}{\includegraphics[height=#1]{#3}}}

\title{\ourbenchmark{}: Benchmarking Preference-Aware Planning with LLMs}

\author{
  \textbf{Md Imbesat Hassan Rizvi$^1$} \ \  \textbf{Subhabrata Dutta$^1$} \ \
  \textbf{Xiaodan Zhu$^2$} \ \  \textbf{Iryna Gurevych$^1$}\\
  $^1$UKP Lab, Department of Computer Science, Technical University of Darmstadt \\
  and National Research Center for Applied Cybersecurity ATHENE, Germany \\
  $^2$Department of Electrical and Computer Engineering \& Ingenuity Labs Research Institute \\
  Queen’s University, Canada\\
  $^1$\href{http://www.ukp.tu-darmstadt.de}{\texttt{http://www.ukp.tu-darmstadt.de}} \quad $^2$\href{mailto:xiaodan.zhu@queensu.ca}{\texttt{xiaodan.zhu@queensu.ca}}
}

\date{}

\begin{document}
\maketitle

\begin{abstract}

Personal preferences shape real-world decisions through rich structures, including composition, priority, trade-offs, contextual scope, optimization, and temporal ordering. Automated planners acting on users' behalf must honour these structures as stated in natural language, yet they have historically been studied in isolation within formal frameworks, while existing benchmarks typically encode preferences as personas or attribute--value constraints, assessed as a whole.
To study these structures jointly within a single grounded, long-horizon plan, we introduce \ourbenchmark{}\footnote{\inlinelogo{0.85em}{0.12em}{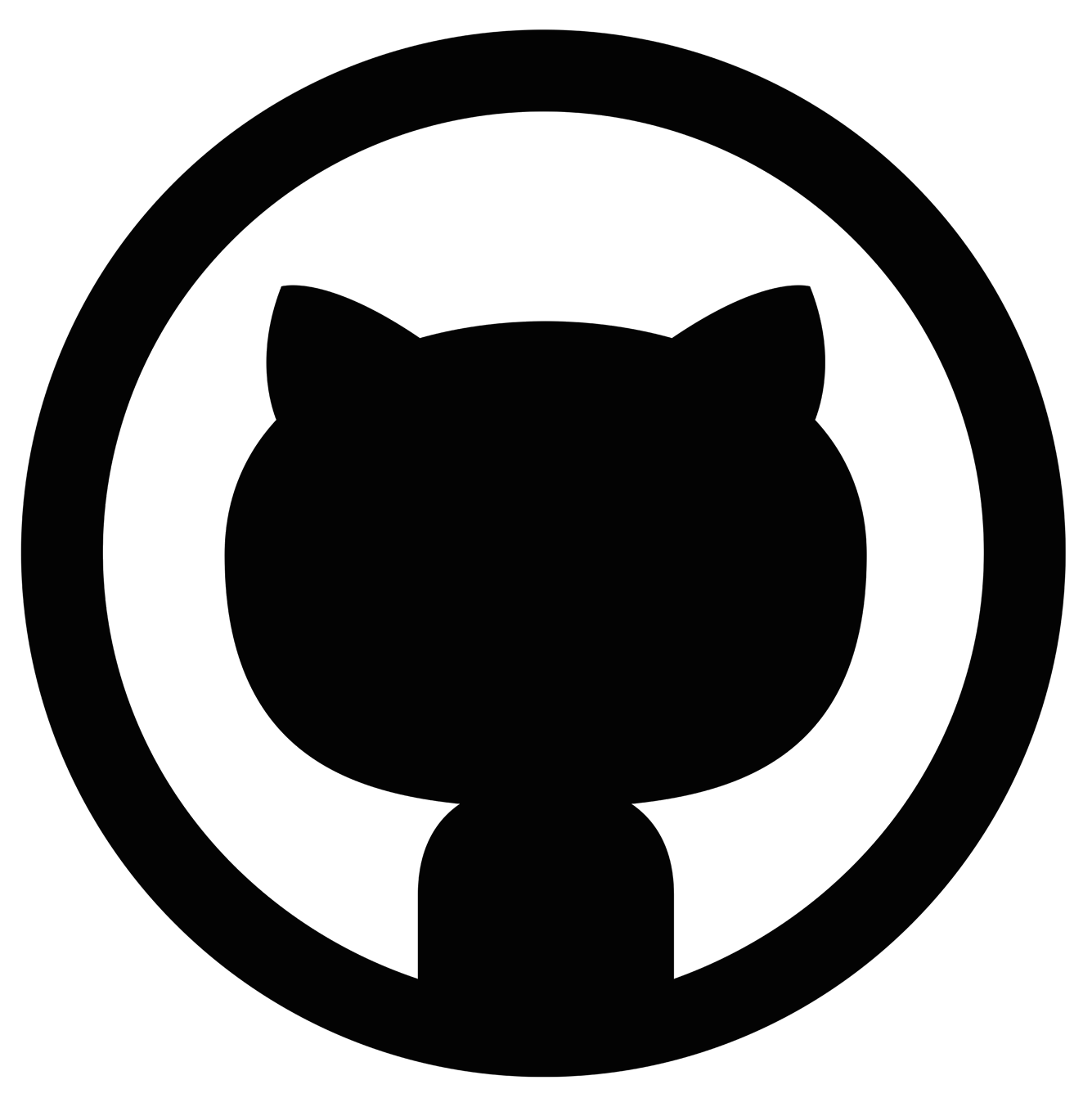}\,Code: \href{https://github.com/UKPLab/arxiv2026-prefertripplan}{\texttt{UKPLab/arxiv2026-prefertripplan}}\newline \inlinelogo{1.05em}{0.2em}{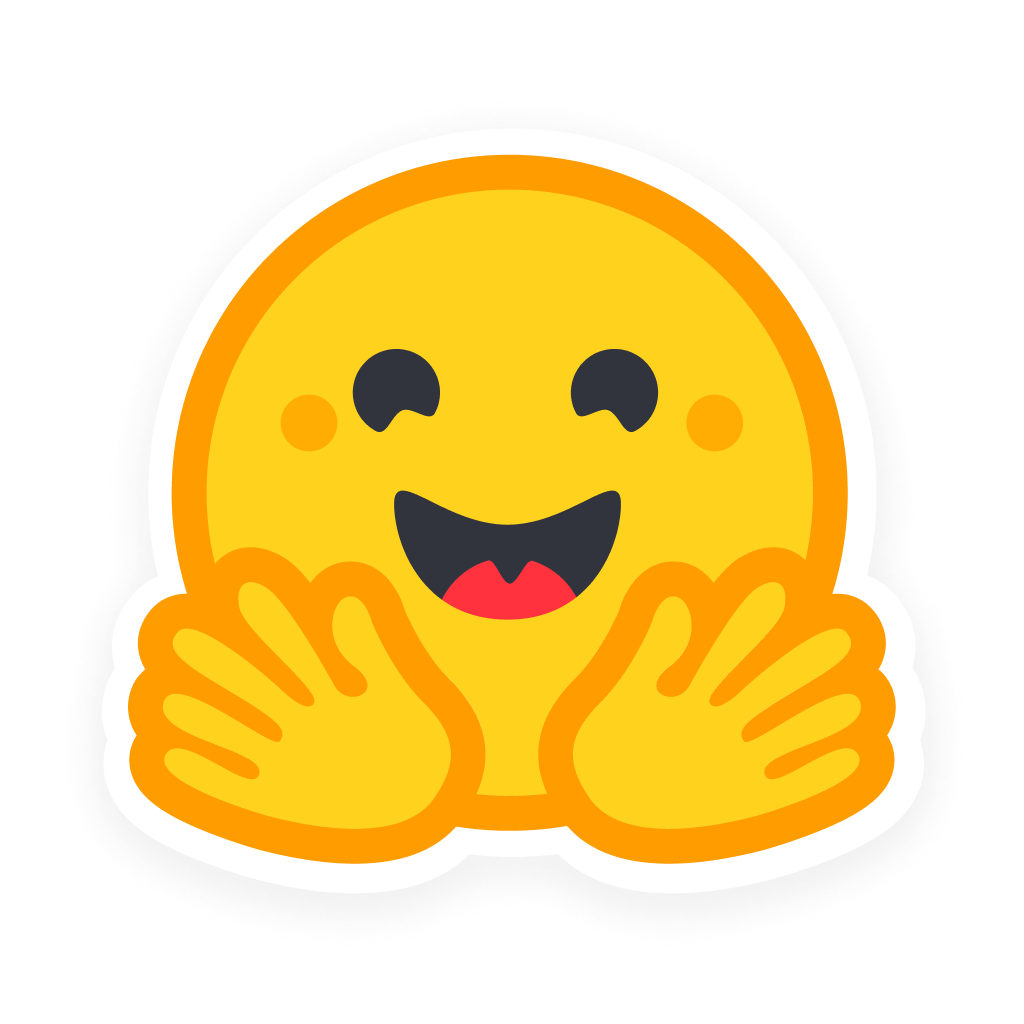}\,HF~Dataset: \href{https://huggingface.co/datasets/UKPLab/PreferTripPlan}{\texttt{UKPLab/PreferTripPlan}}\newline \inlinelogo{0.68em}{0em}{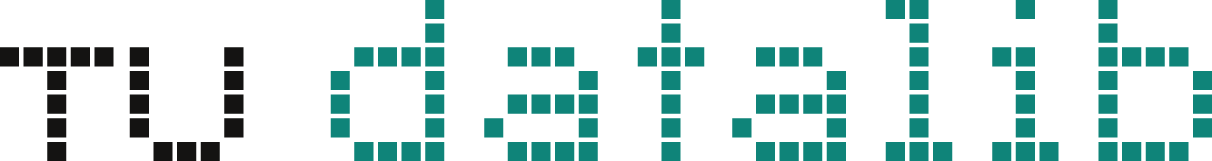}: \href{https://tudatalib.ulb.tu-darmstadt.de/handle/tudatalib/5696}{\texttt{tudatalib/5696}}}, a benchmark for structured preference reasoning, instantiated in multi-day, multi-city travel. As situational requirements routinely change, we pair queries with long-term user profiles from which their preference components may deliberately diverge. Together, these enable \textit{structure-aware evaluation}, diagnosing satisfaction to each preference component. Across 5 LLMs, the best performing model achieves $20.9\%$ preference-compliant plans under direct planning on \texttt{test} set, whereas equipping the same model with an agentic retrieval-and-repair loop using verifier feedback raises this to $31.1\%$. Performance
varies by preference structure and interaction, and models
exhibit profile bias and specification gaming such as inflated trivial satisfaction, sometimes explicitly verbalizing these shortcuts. \ourbenchmark{} provides a testbed for advancing structure- and profile-aware evaluation of preference-aware planning.

\end{abstract}

\section{Introduction}
\label{sec:introduction}

Real-world decisions are shaped by personal preferences that extend beyond task completion and isolated attribute matching (e.g., colour, price, or rating). A shopper may prioritise brand over price, a user may allow a late meeting only when lunch remains free, and a cooking robot may be asked to prepare the vegetarian dishes before the meat ones. As large language models (LLMs) demonstrate increasingly strong reasoning and tool-use capabilities~\citep{wei2022cot,yao2023react,yang2024sweagent,guo2025deepseekr1,rizvi2026spare,barres2026tau2bench}, they are being deployed as planners for complex, long-horizon tasks~\citep{huang2022zeroshotplanners,hao-etal-2023-reasoning,valmeekam2023planbench,erdogan2025planandact,kim2026longhorizon}, acting on users' behalf in applications from web assistants~\citep{cai2025personalwab} to household robots~\citep{wu2023tidybot}. Faithfully honouring user preferences is therefore central to their usefulness. Representing complex preferences requires capturing both individual requirements and the \textit{structural} relationships between them, including logical composition, prioritisation, trade-offs, contextual dependencies, and temporal ordering. These structures have been studied separately across formal preference frameworks, including CP-nets~\citep{boutilier2004cpnets}, lexicographic and compensatory models~\citep{fishburn1975lexipref,keeney1993decisions}, and PDDL3 temporal preferences~\citep{gerevini2005temporalpddl3}. In everyday requests, however, these structures often co-occur, expressed naturally without users needing to be aware of any underlying formalism.

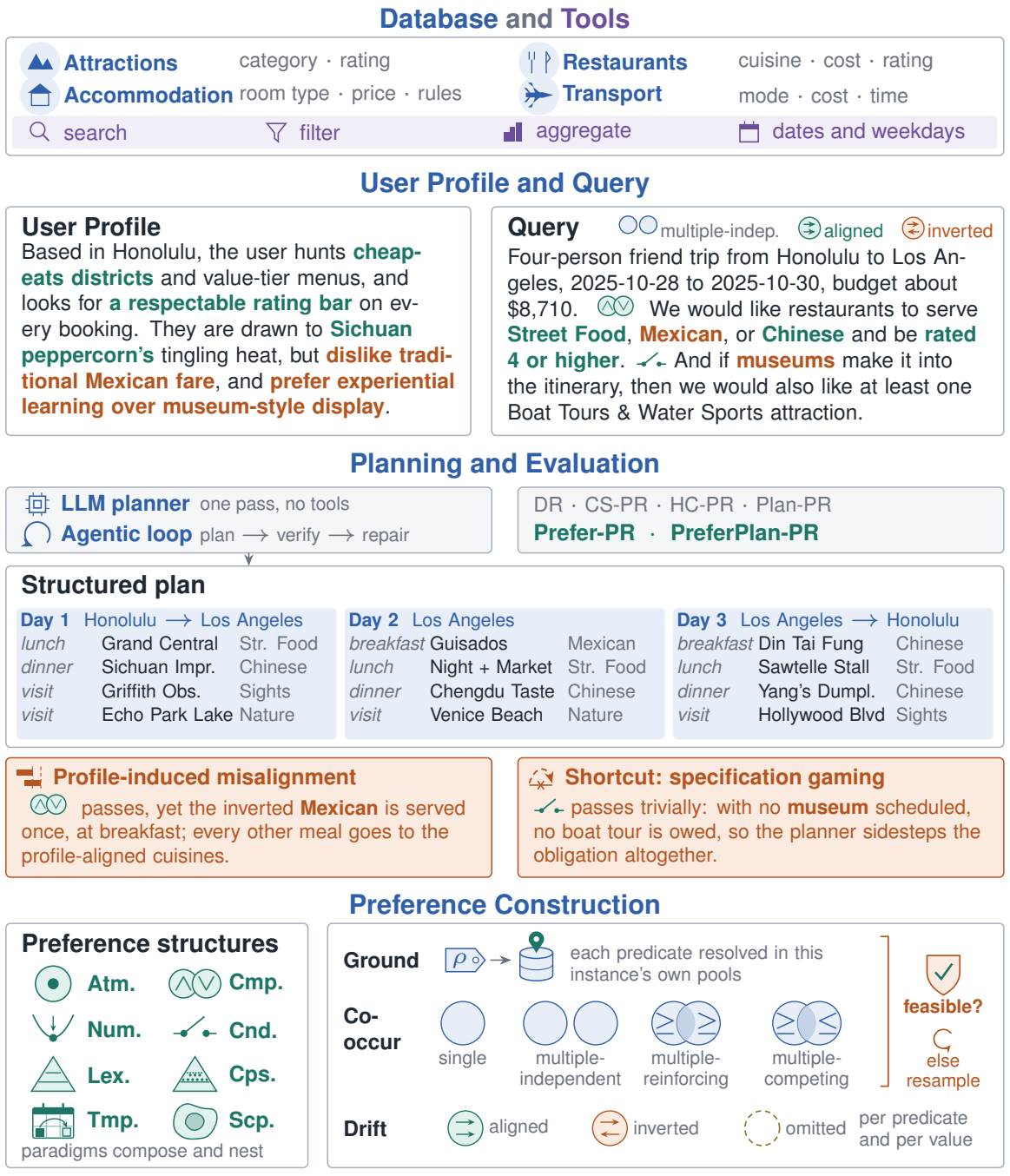
\begin{figure}[t]
\centering
\input{figure_overview_compact}
\caption{Overview of \ourbenchmark{}, illustrating preference construction, user profile and query, and an example plan with its evaluation.}
\label{fig:overview_compact}
\end{figure}

Existing LLM benchmarks leave this setting underexamined, as they simplify preferences in three ways. In \textit{representation}, preferences are typically treated as statements to recall or track~\citep{zhao2025prefeval,jiang2025personamem}, signals inferred from histories~\citep{salemi-etal-2024-lamp,shao-etal-2025-personal}, latent reward models~\citep{zollo2025personalllm}, isolated attribute--value requirements~\citep{xie2024travelplanner}, or broad persona descriptors~\citep{singh-etal-2024-personal,chaudhuri-etal-2025-tripcraft}. Composed requirements are generally limited to logical or sequential combinations~\citep{jiang-etal-2024-followbench,wen2024complexbench,zhang-etal-2025-cfbench}, with even expressive specification languages predominantly instantiating simple constraints and preferences restricted to optimisation objectives~\citep{shao2026chinatravel}. These representational limitations also carry over to \textit{evaluation} as accuracy, judge-based, and persona-level scores typically assess each preference as a whole. Consequently, they offer limited insight into the effects of preference structure and obscure specification gaming~\citep{krakovna2020specification}, including shortcut taking such as trivial satisfaction.
In \textit{grounding}, instruction-following benchmarks typically lack an environment in which requests must be realised, while profile- and history-based benchmarks either infer preferences or align them with the current request~\citep{salemi-etal-2024-lamp,zhao2025prefeval,jiang2025personamem}. This precludes evaluating whether models prioritise situational intent when it diverges from long-term preferences, or solution for a group accommodate preferences without privileging one user, despite evidence that persona conflicts can undermine instruction adherence~\citep{koo-etal-2026-know}.

Addressing these gaps together requires a setting where diverse preference structures naturally co-occur in a grounded environment. Although preference-sensitive decisions arise across everyday tasks, including hotel and restaurant booking~\citep{budzianowski-etal-2018-multiwoz}, customer service~\citep{yao2025taubench,barres2026tau2bench}, calendar scheduling~\citep{zheng2024naturalplan}, and meal planning~\citep{madmoni2024acs}, each typically involves a narrow or homogeneous set of entity types, limiting the diversity of preferences that can be instantiated. Travel planning combines several of these in itineraries, with requirements spanning heterogeneous entities, trip segments, and travellers, and interacting with budget and plan feasibility. Its established use as a testbed for long-horizon LLM planning, supported by sandboxes, user profiles, and plan-validity metrics~\citep{xie2024travelplanner,shao2026chinatravel,cheng-etal-2026-beyond}, provides a grounded basis for evaluating preference compliance.

To this end, we introduce \ourbenchmark{} (Figure~\ref{fig:overview_compact}), a benchmark for preference-aware planning that consolidates eight structurally motivated preference paradigms\footnote{Informed by, but not strictly bound to, formalisms in planning, operation research, and decision making (Section~\ref{sec:relatedwork}), these paradigms abstract away from any single strict calculus. Selected for diversity, these are not exhaustive taxonomy and can be extended with additional structures.} in a single specification, composing entity--attribute predicates to express \textit{what} is preferred, \textit{where} and \textit{when} preferences apply, and \textit{how} criteria are prioritised, traded off, and ordered within a plan. Each query is paired with a long-term user profile that may deliberately omit or invert a predicate, while all preferences remain satisfiable by construction. The same specification supports \textit{structure-aware evaluation}, tracing satisfaction to individual predicates and diagnosing profile-induced misalignment and shortcut-taking, including \textit{trivial} satisfaction. Both the structures and specification are domain-agnostic at their core, relying only on entities and their attributes, and can therefore extend to other planning domains.

Experiments across five LLMs show that the best model achieves only $20.9\%$ preference-compliant plans on \texttt{test} ($21.1\%$ on \texttt{test-large}, Section~\ref{subsec:main}), rising to $31.1\%$ on the same model with agentic retrieval and repair using environmental and self-coded verifier feedback. Performance varies systematically with both preference structure and nature of co-occurring preferences\footnote{Apparent difficulty can be partly confounded by factors such as whether a preference must hold for some or all entities (Section~\ref{subsec:main}).}. Models also exhibit profile bias, neglect lower-priority predicates, and evade conflicting conditional triggers, inflating trivial satisfaction by $35\%$--$48\%$ (Section~\ref{subsec:misalignment_shortcut}). Reasoning traces often expose these shortcuts. Our main contributions are:

\begin{itemize}
[leftmargin=4mm, topsep=-0.5mm, itemsep=-0.5mm]
    \item \textbf{A benchmark for preference-aware planning with heterogeneous structured preferences} spanning eight paradigms, instantiated in multi-day, multi-city, solo and multi-traveller travel scenarios with deliberate query--profile divergence at the predicate level.
    \item \textbf{Structure-aware evaluation} that traces satisfaction and diagnostics to individual preference constituents, enabling analysis of failure modes such as \textit{trivial} satisfaction and selective neglect.
    \item \textbf{An empirical study} of five LLMs in sole-planning and one in agentic setting, examining structural sensitivity, effectiveness of retrieval-and-repair with verifier feedback, and \textit{diagnostics} of profile-induced misalignment and specification gaming.
\end{itemize}

\section{Related Work}
\label{sec:relatedwork}

\paragraph{Preferences in AI and Decision Theory.}
Preferences in AI are represented through diverse formalisms~\citep{domshlak2011preferencesai} capturing various structural aspects, including conditional dependence in CP-nets~\citep{boutilier2004cpnets}, strict priority in lexicographic orders~\citep{fishburn1975lexipref}, threshold-based indifference in semiorders and interval orders~\citep{fishburn1970intransitiveindifference}, compensatory trade-offs in multi-attribute utility~\citep{keeney1993decisions}, and trajectory constraints in PDDL3~\citep{gerevini2005temporalpddl3}. Planning with preferences has developed specialised languages and planners~\citep{baier2008planningpreferences}, such as LPP~\citep{bienvenu2011preferredplans}, which extends PP~\citep{son2006ppplanning} with ordered and Boolean combinations of temporal desires, or automata compilation of temporally extended preferences~\citep{baier2009tepplanning}. We compile diverse preferences informed by prior work but not bound by its formalisms or calculi, grounding them in a real-world planning dataset for structure-aware LLM evaluation that distinguishes active from trivial or vacuous satisfaction~\citep{beer2001vacuity,kupferman2003vacuity}.

\paragraph{Preference Reasoning in LLMs and Planning.}
Personalisation benchmarks test whether LLMs recall, track, or infer user preferences~\citep{zhao2025prefeval,jiang2025personamem,salemi-etal-2024-lamp,zollo2025personalllm} and act on them as agents~\citep{cai2025personalwab,wu2023tidybot}, treating preferences as single statements, attribute-level signals, or latent rewards, typically drawn from profiles or histories rather than a context that may diverge from the request. Instruction-following benchmarks address composition more directly: beyond adding or decomposing constraints~\citep{jiang-etal-2024-followbench,qin-etal-2024-infobench}, ComplexBench~\citep{wen2024complexbench} composes them through conjunction, sequential chains, and selection, propagating failures along dependencies. Most of these benchmarks assess free-text responses without a grounding environment, so satisfaction cannot be verified against actual entities. The agentic exceptions ground actions in a product catalogue~\citep{cai2025personalwab} or household objects~\citep{wu2023tidybot}, but score each preference as a single target item or placement. In planning, travel benchmarks following TravelPlanner~\citep{xie2024travelplanner} add preferences mostly as static profiles, such as personas with category preferences~\citep{singh-etal-2024-personal}, persona axes scored by embedding similarity~\citep{chaudhuri-etal-2025-tripcraft}, and review-mined likes and dislikes~\citep{shao-etal-2025-personal}, or elicit them through dialogue~\citep{deng-etal-2025-retail} and free-form requests~\citep{wang-etal-2025-triptailor}. Recent work adds multi-turn elicitation~\citep{cheng-etal-2026-beyond}, disruption handling~\citep{karmakar-etal-2026-triptide}, multi-dimensional quality~\citep{chen2026traveleval}, and multi-agent constraint handling~\citep{choi2026atlas}. Across both lines, preferences remain attribute-based, or structurally limited, leaving complex structures such as priority, compensation, and optimisation unmodelled, and trivial satisfaction is not distinguished from active compliance. ChinaTravel~\citep{shao2026chinatravel} introduced an expressive DSL, but their constraints instantiation remain simple and preferences optimization objectives. Our work is complementary, placing structure in the preferences themselves and evaluating each against its own semantics.

\section{\ourbenchmark{}}
\label{sec:prefertrip}

\begin{table*}[t]
\centering
\footnotesize
\setlength{\tabcolsep}{3pt}
\begin{adjustbox}{max width=\textwidth}
\begin{tabular}{>{\raggedright\arraybackslash}p{1.9cm}
                  >{\raggedright\arraybackslash}p{4.3cm}
                  >{\raggedright\arraybackslash}p{6.4cm}
                  >{\raggedright\arraybackslash}p{2.9cm}}
\toprule
\textbf{Structure} & \textbf{Description} & \textbf{Evaluation} & \textbf{Grounded example} \\
\midrule
Atomic & A single predicate on an attribute of an entity type, required of some or all such entities. & \emph{Some}: existential i.e. at least one entity meets it; \emph{all}: universal i.e. every entity meets it. Fails if the plan has no such entity. & ``At least one restaurant has a rating $\ge$ 4.'' \\
\rowcolor{bandgrey}Composite & Logical compositions of child preferences by \emph{and}, \emph{or}, or \emph{not}. & \emph{And}: all parts hold, scored by their average; \emph{or}: any part holds, scored by the best; \emph{not}: the part fails, scored by its complement. & ``All restaurants rated $\geq 4$, and serving Mexican and Indian.'' \\
Conditional & A trigger-dependent relation where an antecedent activates a consequent. & Judged by the \emph{consequent} preference when the condition holds. \emph{Trivial:} the condition never holds. & ``If a hiking attraction, then also a spa.'' \\
\rowcolor{bandgrey}Lexicographic & Preferences ranked by strict priority. & Top-ranked one must pass. Lower ranks cannot change the evaluation but add to the score without ever outweighing a higher rank. & ``Cultural attractions first; rating is secondary.'' \\
Numeric & Minimize or maximize the average, sum, minimum, or maximum of a numeric attribute over matching entities. & Scored by normalized position within the attainable range. Passes above a threshold (e.g., top quartile), else a pure objective. Range and threshold come from dataset statistics. & ``Minimize average per-person restaurant price.'' \\
\rowcolor{bandgrey}Compensatory & An ideal criterion, a relaxed fallback over the same entity type, and a compensating condition (possibly over another entity type) that permits the fallback. & Entities score, in decreasing order, as ideal, compensated fallback, uncompensated fallback, or below fallback. Passes only if ideal or compensated. & ``Hotel $\geq 4$; $\geq 3$ provided that day's dining is $\geq 4.5$.'' \\
Scoped & Evaluation of an inner preference restricted to sub-plan defined by a filter preference. & Judged by the inner preference on scoped part. \emph{Trivial:} nothing falls in the scope. & ``When an attracttion is a museum, it should be rated $\geq 4.5$.'' \\
\rowcolor{bandgrey}Temporal & Occurrence, persistence, or order of events via nine PDDL3-inspired trajectory constraints. & Passes if the trajectory constraints are not violated. Scored by their average. Single-event constraints check occurrence or persistence. Two-event constraints check order relative to the reference, failing if it never occurs. \emph{Trivial:} no occurrence for \emph{at most once}, or a two-event constraint whose trigger event never occurs. & ``A museum sometime before the first boat tour.'' \\
\bottomrule
\end{tabular}
\end{adjustbox}
\caption{The eight structural paradigms of preferences in \ourbenchmark{}, each with a
description, its evaluation criteria, and a grounded example.
Formal semantics and per-operator scoring are in Algorithm~\ref{alg:paradigm_eval}.}
\label{tab:paradigm_summary}
\end{table*}

\begin{table}[t]
    \centering
    \footnotesize
    \setlength{\tabcolsep}{1.5pt}
    {\scriptsize
    \begin{tabular*}{\columnwidth}{@{\extracolsep{\fill}}lrlrlrlr@{}}
        \toprule
        \multicolumn{8}{@{}l}{\footnotesize\textit{(a) Rationales per paradigm}} \\
        \midrule
        Atomic  & 28 & Composite    & 17 & Conditional & 10 & Lexicographic & 15 \\
        Numeric & 11 & Compensatory & 15 & Scoped      & 29 & Temporal$^{\ddagger}$ & 94 \\
        \multicolumn{8}{@{}p{\columnwidth}@{}}{\leavevmode\leaders\hbox to 3pt{\hss\rule[0.5ex]{1.5pt}{0.4pt}\hss}\hfill\kern0pt} \\[-3pt]
    \end{tabular*}\\
    \begin{tabular*}{\columnwidth}{@{\extracolsep{\fill}}lrlrlr@{}}
        $^{\ddagger}$Always & 6 & Sometime        & 12 & Within         & 14 \\
        At-most-once        & 15 & Hold-during    &  8 & Hold-after     &  9 \\
        Sometime-before     & 8 & Sometime-after  &  9 & Always-within  & 13 \\
    \end{tabular*}}\\[-1pt]
    \setlength{\tabcolsep}{1.6pt}\setlength{\aboverulesep}{0pt}\setlength{\belowrulesep}{0pt}\renewcommand{\arraystretch}{1.2}
    \newcommand{\rc}[1]{\rotatebox{90}{#1\hspace{2pt}}}
    \begin{adjustbox}{max width=\columnwidth}
    \begin{tabular}{@{}l*{5}{>{\columncolor{bandgrey}}r}*{3}{r}*{3}{>{\columncolor{bandgrey}}r}*{3}{r}@{}}
        \midrule
        \multicolumn{15}{@{}l}{\rule[-0.9ex]{0pt}{3ex}\textit{(b) Split composition}} \\
        \midrule
         & \multicolumn{5}{>{\columncolor{bandgrey}}c}{Co-occurrence} & \multicolumn{3}{c}{Drift}
         & \multicolumn{3}{>{\columncolor{bandgrey}}c}{Days} & \multicolumn{3}{c@{}}{Difficulty} \\
        \cmidrule(lr){2-6}\cmidrule(lr){7-9}\cmidrule(lr){10-12}\cmidrule(l){13-15}
         & \rc{Single} & \rc{Multi-indep.} & \rc{Multi-reinf.} & \rc{Multi-comp.} & \rc{No pref.$^{\dagger}$}
         & \rc{Align.} & \rc{Omit.} & \rc{Inv.}
         & 3 & 5 & 7
         & \rc{Easy} & \rc{Med.} & \rc{Hard} \\
        \midrule
        \texttt{test}   &  75 &  47 &  52 &  51 &  0 &  68 &  79 &  78 &  64 &  88 &  73 &  75 &  75 &  75 \\
        \texttt{test-L} & 346 & 193 & 269 & 179 & 13 & 300 & 351 & 349 & 308 & 351 & 341 & 348 & 333 & 319 \\
        \bottomrule
    \end{tabular}
    \end{adjustbox}
    \caption{Rationale pool and released-split composition. (a) Human-authored rationales per paradigm from which preferences are instantiated using a greedy least-used sampler which balances paradigms and \texttt{Temporal} modalities. $^{\ddagger}$\texttt{Temporal} rationales per sub-paradigms. (b) Queries per split by preference co-occurrence, profile drift, trip length in days, and difficulty. \texttt{test-large} (\texttt{test-L}) retains TravelPlanner's query distribution, with greedy least-used first sampler for balancing preferences. \texttt{test} is a subset of \texttt{test-L} with an equal number of queries per difficulty level. $^{\dagger}$Satisfiable preferences could not be created.}
    \label{tab:dataset_composition}
    \phantomsection\label{tab:human_rationales}
\end{table}

We model preferences across eight diverse paradigms, specified using one or more predicates combined structurally to capture composition, priority, trade-offs, contextual scope, optimization, and temporal ordering. Table~\ref{tab:paradigm_summary} outlines the domain-agnostic preference structures and evaluation logic adopted in our benchmark. Notationally, we denote \textit{predicates} as $\rho=(\tau,a,\mathrm{op},V,q)$, where $\tau$ is an entity type and an attribute $a$ of an entity $e\in\tau$ is evaluated against value(s) $V$ using operation $\mathrm{op}$. Quantifier $q\in\{\exists,\forall\}$ (\texttt{any}/\texttt{all}) aggregates across all $\tau$-entities in plan $\mathcal{P}$. Evaluating preference $p$ on $\mathcal{P}$ produces a structured evaluation down to each of its predicate through a recorded trace of $\mathrm{pass}(p,\mathcal{P})$, continuous score $s(p,\mathcal{P})\in[0,1]$, and triviality flag $\mathrm{triv}(p,\mathcal{P})$. Algorithm~\ref{alg:paradigm_eval} formally specifies the evaluation of each paradigm in this notation. As the predicate semantics is domain-agnostic, $\tau$, $a$, and $V$ are grounded in the entity types and attributes of a target domain. For \ourbenchmark{}, we adopt and extend these components from TravelPlanner~\citep{xie2024travelplanner} grounded in travel-specific entity types, attributes, operators, values, and quantifiers (Table~\ref{tab:op_vocab} and Table~\ref{tab:entity_vocab}). An instantiated preference (\texttt{Restaurant}, \texttt{rating}, $\geq$, $4$, $\forall$) thus expresses ``every restaurant we visit should be rated 4 or higher.'' We next describe each step of our dataset construction.

We represent each base query as $x=(o,g,\mathbf{d},m,C,B,\ell)$, specifying origin $o$, destination $g$, travel dates $\mathbf{d}$ ($\lvert\mathbf{d}\rvert=D$ days), number of travellers $m$, hard constraints $C$, budget $B$, and optional instance category $\ell\in\Lambda$. We construct a dataset $\mathcal{X}=\{x_i\}_{i=1}^{N}$ by sampling query components against a database $\mathcal{D}$ containing entities of types $\mathcal{T}$. For convenience, we derive both $\mathcal{D}$ and $\mathcal{X}$ from TravelPlanner~\citep{xie2024travelplanner}, adopting its constraint-difficulty categories $\{\textit{easy},\textit{medium},\textit{hard}\}$ as $\Lambda$. To augment queries with structured preferences, we first manually construct a pool of preference templates $\mathcal{R}$ including \textit{rationales}, distributed across the paradigms in Table~\ref{tab:paradigm_summary}. Each rationale captures a real-world consideration, covering budget discipline, group diversity, activity prioritisation, thematic pairing, logistical convenience, attribute consistency, quality pacing, and situational purpose. For instance, limiting the earlier restaurant-rating example to $\texttt{city\_index}=1$, instantiates a \texttt{Scoped} preference motivated by \textit{quality pacing} rationale: ``the first-city meals set the mood of the trip for us, later cities can relax.'' The rationale pool per paradigm is provided in Table~\ref{tab:dataset_composition}, while additional examples are provided in Table~\ref{tab:rationale_examples}.

\paragraph{Grounded preference construction.}
For query $x$, we heuristically partition budget $B$ into $B_{\tau}$ for $\tau\in\{\texttt{Accommodation},\allowbreak\texttt{Restaurant},\allowbreak\texttt{Attraction},\allowbreak\texttt{Transportation}\}$. We define a range $[\alpha_{l}B_{\tau}, \alpha_{u}B_{\tau}]$ for setting scalar-attribute thresholds for predicates\footnote{$\alpha_{l}{=}0.5$; $\alpha_{u}{=}1.5$ for $\forall$, conservative as costs add up; $2$ for $\exists$.}. We filter $\mathcal{D}$ against hard constraints $C$ and additional constraints derived from TravelPlanner's commonsense criteria (e.g., minimum stay or entity availability) to form query-specific database $\mathcal{D}_x$ with candidate cities $\mathcal{V}$. For queries where destination $g$ is a state, we fix an ordered $n$-city tour $T$ as the trip skeleton, selecting cities with the largest pools of constraint-satisfying entities\footnote{We include landmark cities $\mathcal{L} \in \mathcal{R}$, and assign decaying weights for city-specific grounding without dominance.} and favouring tours traversable via a single admissible transport mode within a fixed budget share.\footnote{Single-mode connectivity avoids TravelPlanner's prohibited mode combinations and ensures a feasible route while leaving mode choice to the planner.}

We sample preferences $\mathcal{Q}$ from the template bank $\mathcal{R}$, mirroring TravelPlanner's categorisation $\ell$: \emph{easy} instances draw a single preference, while \emph{medium} and \emph{hard} draw co-occurring pairs for tractability. Specifically, \emph{medium} pairs an atomic and a complex preference\footnote{For co-occurring generation, we treat complex preferences as those that are neither atomic nor composite.}, and \emph{hard} pairs a composite and a complex preference. We categorize co-occuring preferences as \textit{independent} if they share no entity attributes; \textit{reinforcing} if they share an entity attribute in the same direction, such that improving one benefits the other (e.g., minimizing restaurant cost alongside requiring cost $\leq 40$); or \textit{competing} if they share an entity attribute in opposite directions, such that improving one may violate the other (e.g., minimising restaurant cost alongside $\text{cost} \ge 20$). Within each difficulty level, a greedy least-used sampler balances paradigms, \texttt{Temporal} sub-paradigms, and rationales, targeting a predefined co-occurrence distribution.\footnote{To ensure diversity and feasibility, \texttt{test-large} targets $30\%$ independent, and $\approx40\%$ of shared-attribute pairs as competing.} While additional preferences per query would increase complexity, our experiments confirm that this setup suffices for structure-based analysis.

We ground sampled templates by reconciling categorical values with hard constraints $C$ and instantiating scalar thresholds from template-specified quantiles, clamped to the corresponding $B_\tau$ bands. After grounding, reinforcing and competing pairs are checked and adjusted as needed to preserve their intended directional relationships. Each candidate preference or pair is checked to ensure \emph{admissibility} (non-empty entity matches, valid tour cities, and feasible flight legs), \emph{non-triviality} (not vacuous or pinned to attribute extremes), \emph{budget bounded} (within $B_\tau$ heuristics), and \emph{joint feasibility set} (sufficient entity-pool size along $T$)\footnote{Considering all $q=\texttt{all}$ predicates and constraints.}. When feasibility requires a budget above the initial $B$, we use binary search to find the smallest multiplier $\beta\in[1,\bar{\beta}]$ that restores feasibility and update the emitted budget accordingly.\footnote{We set $\bar{\beta}=1.5$ to limit budget relaxation and preserve query intent.} A small number of queries with no valid tour or preference can be constructed are retained with $\mathcal{Q}=\emptyset$.

\paragraph{User profile and profile-query deviation.}
We derive the user profile $u$ from $(C,\mathcal{Q},g)$ by decomposing them into atomic trait sources, treating categorical values individually, and mapping each to a curated phrase under a TravelPlanner+~\citep{singh-etal-2024-personal} profile schema. To evaluate profile--query discrepancies, we assign each instance a drift mode $d\in\{\mathrm{aligned},\mathrm{omission},\mathrm{inversion}\}$ via balanced sampling, either dropping selected traits (\emph{omission}) or reversing their polarity (\emph{inversion}). Drift alters a random subset of deduplicated traits\footnote{Sampled to be $0.25$--$0.5$ of the total deduplicated traits.} assigned exclusively to $u$, leaving $x$ and $\mathcal{Q}$ intact. We then verbalise profiles (third-person) and queries (first-person) with \texttt{gpt-5.4-mini} using its default sampling parameters, prompting explicit realisation of all values, quantifier scope, and preference components\footnote{We refined the prompt over 10 iterations, manually inspecting its outputs on 5 random instances/iteration.} (Appendix~\ref{app:prompt_verbalization}). Table~\ref{tab:dataset_composition} summarises the splits: \texttt{test-large} covers the full TravelPlanner test set, while \texttt{test} provides a smaller balanced sample for rapid experimentation.

\section{Experiments and Results}
\label{sec:experiments}

\subsection{Experimental Setup}
\label{subsec:setup}

\begin{table*}[t]
\centering
\scriptsize
\setlength{\tabcolsep}{2pt}
\begin{adjustbox}{max width=\textwidth}
\begin{tabular}{l r rr rr rr c c @{\hspace{1.0em}} r rr rr rr c c}
\toprule
& \multicolumn{9}{c}{\texttt{test} (\#225)} & \multicolumn{9}{c}{\texttt{test-large} (\#1000)} \\
\cmidrule(lr){2-10} \cmidrule(lr){11-19}
& & \multicolumn{2}{c}{CS-PR} & \multicolumn{2}{c}{HC-PR} & \multicolumn{2}{c}{Prefer-PR} & Plan & Prefer & & \multicolumn{2}{c}{CS-PR} & \multicolumn{2}{c}{HC-PR} & \multicolumn{2}{c}{Prefer-PR} & Plan & Prefer \\
\cmidrule(lr){3-4}\cmidrule(lr){5-6}\cmidrule(lr){7-8}\cmidrule(lr){12-13}\cmidrule(lr){14-15}\cmidrule(lr){16-17}
Model & DR & mi. & ma. & mi. & ma. & mi. & ma. & PR & Plan-PR & DR & mi. & ma. & mi. & ma. & mi. & ma. & PR & Plan-PR \\
\midrule
\texttt{Gemma-4-26B} & 100.0 & 66.4 & 5.3 & 12.6 & 6.2 & 66.4 & 53.3 & 3.6 & 3.1 & 100.0 & 66.0 & 3.8 & 8.7 & 5.6 & 65.3 & 53.5 & 2.2 & 1.5 \\
\texttt{Qwen-3.8-27B} & 100.0 & \textbf{87.4} & \textbf{29.8} & \textbf{75.3} & \underline{62.7} & 85.6 & \textbf{80.9} & \textbf{23.1} & \textbf{20.9} & 100.0 & \textbf{87.2} & \textbf{31.6} & \textbf{73.3} & \underline{62.0} & \underline{86.2} & \underline{80.6} & \textbf{24.9} & \textbf{21.1} \\
\texttt{Nemotron-3-Ultra} & 100.0 & 78.7 & 12.4 & 68.6 & 60.4 & \underline{86.7} & \textbf{80.9} & 9.8 & 8.9 & 99.9 & 77.6 & 10.6 & 61.7 & 56.0 & 85.2 & 78.8 & 8.6 & 7.4 \\
\texttt{DeepSeek-V4-Flash} & 100.0 & 80.8 & \underline{16.9} & 69.0 & \underline{62.7} & 85.6 & \underline{79.6} & \underline{16.0} & \underline{14.2} & 100.0 & 80.5 & \underline{16.2} & 65.6 & 60.9 & 86.1 & 79.9 & \underline{14.7} & \underline{12.7} \\
\texttt{GPT-5.6-terra} & 100.0 & \underline{81.6} & 8.9 & \underline{69.8} & \textbf{65.8} & \textbf{87.2} & \textbf{80.9} & 7.6 & 7.6 & 99.9 & \underline{81.5} & 8.8 & \underline{72.5} & \textbf{68.3} & \textbf{88.9} & \textbf{83.2} & 7.9 & 7.2 \\
\bottomrule
\end{tabular}
\end{adjustbox}
\caption{Results on existing and introduced metrics. DR: Delivery Rate, PR: pass rate, CS: Commonsense, HC: Hard Constraint. mi. and ma. indicate micro and macro aggregation. All values in \%.}
\label{tab:tp_metrics}
\end{table*}

\paragraph{Models.}
We evaluate five LLMs spanning proprietary and open-weight families and an order of magnitude in parameter count: \texttt{GPT-5.6-terra}, \texttt{Nemotron-3-Ultra-550B-A55B}, \texttt{DeepSeek-V4-Flash-284B-A13B}, \texttt{Qwen-3.8-27B}, and \texttt{Gemma-4-26B-A4B}. We use model-recommended sampling settings, with a uniform 16,384-token budget and high (or medium, if unsupported) reasoning effort. Results are averaged over 3 runs unless otherwise stated.

\paragraph{Evaluation protocol.}
We adopt both TravelPlanner setups~\citep{xie2024travelplanner}. In direct \textit{sole-planning} mode, evaluated on both \texttt{test} and \texttt{test-large}, reference information is provided upfront isolating planning from retrieval. In \textit{agentic} mode, the planner starts from the query and the database, gathering information through tools during planning. Beyond TravelPlanner's retrieval tools and scratchpad, we provide filtering and aggregation tools over retrieved pools. Plans are verified by two complementary feedback in an iterative loop: TravelPlanner's \texttt{ReactReflectEnv} (partially covering commonsense and hard constraints) and query-derived verification checks written by the agent itself, extending coverage to preferences in an isolated sandbox without evaluator access. Any failed check triggers repair until both verification pass or the iteration limit is reached. The agent can revise its own checks it deems faulty, and the harness returns the top-scoring candidate across iterations. Due to computational cost, we run the agentic setup on \texttt{test} for the strongest sole-planning model (\texttt{Qwen-3.8-27B}). See Appendix~\ref{app:agentic} for full configurations.

\paragraph{Metrics.}
Following TravelPlanner, we report \textit{Delivery Rate} (DR), \textit{Commonsense Pass Rate} (CS-PR), and \textit{Hard Constraint Pass Rate} (HC-PR), as well as the composite \textit{Plan-PR}, which requires delivery and full satisfaction of all commonsense and hard constraints. We additionally introduce Preference Pass Rate (\textit{Prefer-PR}) and \textit{PreferPlan-PR}, which extends \textit{Plan-PR} by requiring satisfaction of preferences in a plan. We report the individual pass rates—CS-PR, HC-PR, and Prefer-PR—using both \textit{micro} and \textit{macro} aggregation. Micro-PR measures the fraction of applicable checks satisfied across all plans, whereas macro-PR measures the fraction of plans satisfying all applicable checks:

\begin{equation}
\text{micro-PR} = \frac{\sum_{p \in P} \sum_{c \in C_p} \mathbf{1}_{\text{passed}(c,p)}}{\sum_{p \in P} |C_p|}
\end{equation}
\begin{equation}
\text{macro-PR} = \frac{\sum_{p \in P} \mathbf{1}_{\text{passed}(C_p,p)}}{|P|}
\end{equation}

where $P$ is the set of evaluated plans, $C_p$ denotes the commonsense checks, hard constraints, or preferences applicable to plan $p$, and $\text{passed}(x,y)$ indicates whether plan $y$ satisfies a check $x$.

\subsection{Main Results}
\label{subsec:main}

Table~\ref{tab:tp_metrics} reports consistent model performance across both splits with saturated delivery, indicating the bottleneck lies in plan content. \texttt{Qwen-3.8-27B} attains the highest PreferPlan-PR ($20.9/21.1\%$ on \texttt{test}/\texttt{test-large}), outperforming even larger models. We, therefore, also adopt it for the agentic setup (Section~\ref{subsec:agentic}). \texttt{GPT-5.6-terra} attains the best or near-best pass rates on most metrics but a markedly lower macro CS-PR, largely due to repeated restaurants, a commonsense violation intentionally captured by the existing evaluation scheme\footnote{Sharing a model family with the verbalization pipeline (\texttt{gpt-5.4-mini}) yields no overall advantage.}. Diverging micro and macro rates indicate that violations are distributed across instances and long-horizon plan steps. With at most two preferences refining existing constraints, PreferPlan-PR trails Plan-PR by $0.7$--$3.8$ percentage points on \texttt{test-large}, with the gap widening as the Plan-PR improves, highlighting preferences' increasingly discriminative role in filtering otherwise admissible plans.

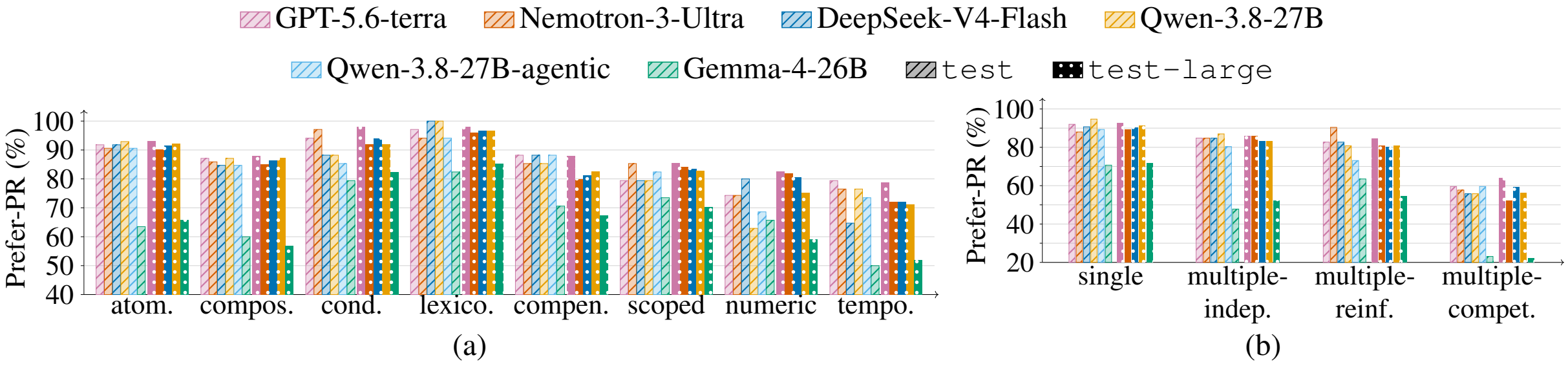
\begin{figure*}[t]
\centering
    \definecolor{cGpt}{HTML}{CC79A7}
    \definecolor{cNem}{HTML}{D55E00}
    \definecolor{cDs}{HTML}{0072B2}
    \definecolor{cQwen}{HTML}{E69F00}
    \definecolor{cAgentic}{HTML}{56B4E9}
    \definecolor{cGemma}{HTML}{009E73}
{\footnotesize \tikz[baseline=-0.6ex]{\fill[cGpt,fill opacity=0.28](0,-0.08)rectangle(0.3,0.08);\fill[pattern=north east lines,pattern color=cGpt](0,-0.08)rectangle(0.3,0.08);\draw[cGpt,line width=0.3pt](0,-0.08)rectangle(0.3,0.08);}\,GPT-5.6-terra\hspace{1.2em}\tikz[baseline=-0.6ex]{\fill[cNem,fill opacity=0.28](0,-0.08)rectangle(0.3,0.08);\fill[pattern=north east lines,pattern color=cNem](0,-0.08)rectangle(0.3,0.08);\draw[cNem,line width=0.3pt](0,-0.08)rectangle(0.3,0.08);}\,Nemotron-3-Ultra\hspace{1.2em}\tikz[baseline=-0.6ex]{\fill[cDs,fill opacity=0.28](0,-0.08)rectangle(0.3,0.08);\fill[pattern=north east lines,pattern color=cDs](0,-0.08)rectangle(0.3,0.08);\draw[cDs,line width=0.3pt](0,-0.08)rectangle(0.3,0.08);}\,DeepSeek-V4-Flash\hspace{1.2em}\tikz[baseline=-0.6ex]{\fill[cQwen,fill opacity=0.28](0,-0.08)rectangle(0.3,0.08);\fill[pattern=north east lines,pattern color=cQwen](0,-0.08)rectangle(0.3,0.08);\draw[cQwen,line width=0.3pt](0,-0.08)rectangle(0.3,0.08);}\,Qwen-3.8-27B\\[1pt]
\tikz[baseline=-0.6ex]{\fill[cAgentic,fill opacity=0.28](0,-0.08)rectangle(0.3,0.08);\fill[pattern=north east lines,pattern color=cAgentic](0,-0.08)rectangle(0.3,0.08);\draw[cAgentic,line width=0.3pt](0,-0.08)rectangle(0.3,0.08);}\,Qwen-3.8-27B-agentic\hspace{1.2em}\tikz[baseline=-0.6ex]{\fill[cGemma,fill opacity=0.28](0,-0.08)rectangle(0.3,0.08);\fill[pattern=north east lines,pattern color=cGemma](0,-0.08)rectangle(0.3,0.08);\draw[cGemma,line width=0.3pt](0,-0.08)rectangle(0.3,0.08);}\,Gemma-4-26B\hspace{1.2em}\tikz[baseline=-0.6ex]{\fill[black,fill opacity=0.28](0,-0.08)rectangle(0.3,0.08);\fill[pattern=north east lines,pattern color=black](0,-0.08)rectangle(0.3,0.08);\draw[black,line width=0.3pt](0,-0.08)rectangle(0.3,0.08);}\,\texttt{test}\hspace{1.2em}\tikz[baseline=-0.6ex]{\fill[black](0,-0.08)rectangle(0.3,0.08);\fill[pattern=dots,pattern color=white](0,-0.08)rectangle(0.3,0.08);\draw[black,line width=0.3pt](0,-0.08)rectangle(0.3,0.08);}\,\texttt{test-large}}\par\vspace{2pt}
\captionsetup[subfigure]{skip=1pt}
\begin{subfigure}[b]{0.600\textwidth}
\centering
\resizebox{\linewidth}{!}{%
\begin{tikzpicture}[every node/.style={font=\fontsize{20.0pt}{24.0pt}\selectfont}]
    \draw[gray!35] (-1.465,0.000) -- (19.875,0.000);
    \draw[gray!35] (-1.465,0.725) -- (19.875,0.725);
    \draw[gray!35] (-1.465,1.450) -- (19.875,1.450);
    \draw[gray!35] (-1.465,2.175) -- (19.875,2.175);
    \draw[gray!35] (-1.465,2.900) -- (19.875,2.900);
    \draw[gray!35] (-1.465,3.625) -- (19.875,3.625);
    \draw[gray!35] (-1.465,4.350) -- (19.875,4.350);
    \draw[->] (-1.465,0.000) -- (-1.465,4.630);
    \draw[->] (-1.465,0.000) -- (19.975,0.000);
    \draw (-1.465,0.000) -- (-1.545,0.000);
    \node[anchor=east] at (-1.585,0.000) {40};
    \draw (-1.465,0.725) -- (-1.545,0.725);
    \node[anchor=east] at (-1.585,0.725) {50};
    \draw (-1.465,1.450) -- (-1.545,1.450);
    \node[anchor=east] at (-1.585,1.450) {60};
    \draw (-1.465,2.175) -- (-1.545,2.175);
    \node[anchor=east] at (-1.585,2.175) {70};
    \draw (-1.465,2.900) -- (-1.545,2.900);
    \node[anchor=east] at (-1.585,2.900) {80};
    \draw (-1.465,3.625) -- (-1.545,3.625);
    \node[anchor=east] at (-1.585,3.625) {90};
    \draw (-1.465,4.350) -- (-1.545,4.350);
    \node[anchor=east] at (-1.585,4.350) {100};
    \node[rotate=90] at (-3.125,2.175) {Prefer-PR (\%)};
    \node[anchor=base] at (0.000,-0.480) {atom.};
    \node[anchor=base] at (2.630,-0.480) {compos.};
    \node[anchor=base] at (5.260,-0.480) {cond.};
    \node[anchor=base] at (7.890,-0.480) {lexico.};
    \node[anchor=base] at (10.520,-0.480) {compen.};
    \node[anchor=base] at (13.150,-0.480) {scoped};
    \node[anchor=base] at (15.780,-0.480) {numeric};
    \node[anchor=base] at (18.410,-0.480) {tempo.};
    \draw[fill=cGpt,fill opacity=0.28,draw=cGpt,line width=0.28pt] (-1.1598,0) rectangle (-0.9629,3.7555);
    \draw[pattern=north east lines,pattern color=cGpt,draw=none] (-1.1598,0) rectangle (-0.9629,3.7555);
    \draw[fill=cNem,fill opacity=0.28,draw=cNem,line width=0.28pt] (-0.9525,0) rectangle (-0.7556,3.6685);
    \draw[pattern=north east lines,pattern color=cNem,draw=none] (-0.9525,0) rectangle (-0.7556,3.6685);
    \draw[fill=cDs,fill opacity=0.28,draw=cDs,line width=0.28pt] (-0.7453,0) rectangle (-0.5484,3.7555);
    \draw[pattern=north east lines,pattern color=cDs,draw=none] (-0.7453,0) rectangle (-0.5484,3.7555);
    \draw[fill=cQwen,fill opacity=0.28,draw=cQwen,line width=0.28pt] (-0.5380,0) rectangle (-0.3411,3.8353);
    \draw[pattern=north east lines,pattern color=cQwen,draw=none] (-0.5380,0) rectangle (-0.3411,3.8353);
    \draw[fill=cAgentic,fill opacity=0.28,draw=cAgentic,line width=0.28pt] (-0.3307,0) rectangle (-0.1338,3.6685);
    \draw[pattern=north east lines,pattern color=cAgentic,draw=none] (-0.3307,0) rectangle (-0.1338,3.6685);
    \draw[fill=cGemma,fill opacity=0.28,draw=cGemma,line width=0.28pt] (-0.1235,0) rectangle (0.0735,1.7037);
    \draw[pattern=north east lines,pattern color=cGemma,draw=none] (-0.1235,0) rectangle (0.0735,1.7037);
    \draw[fill=cGpt,draw=none] (0.1338,0) rectangle (0.3307,3.8570);
    \draw[pattern=dots,pattern color=white,draw=none] (0.1338,0) rectangle (0.3307,3.8570);
    \draw[fill=cNem,draw=none] (0.3411,0) rectangle (0.5380,3.6322);
    \draw[pattern=dots,pattern color=white,draw=none] (0.3411,0) rectangle (0.5380,3.6322);
    \draw[fill=cDs,draw=none] (0.5484,0) rectangle (0.7453,3.7337);
    \draw[pattern=dots,pattern color=white,draw=none] (0.5484,0) rectangle (0.7453,3.7337);
    \draw[fill=cQwen,draw=none] (0.7556,0) rectangle (0.9525,3.7917);
    \draw[pattern=dots,pattern color=white,draw=none] (0.7556,0) rectangle (0.9525,3.7917);
    \draw[fill=cGemma,draw=none] (0.9629,0) rectangle (1.1598,1.8705);
    \draw[pattern=dots,pattern color=white,draw=none] (0.9629,0) rectangle (1.1598,1.8705);
    \draw[fill=cGpt,fill opacity=0.28,draw=cGpt,line width=0.28pt] (1.4702,0) rectangle (1.6671,3.4147);
    \draw[pattern=north east lines,pattern color=cGpt,draw=none] (1.4702,0) rectangle (1.6671,3.4147);
    \draw[fill=cNem,fill opacity=0.28,draw=cNem,line width=0.28pt] (1.6775,0) rectangle (1.8744,3.3277);
    \draw[pattern=north east lines,pattern color=cNem,draw=none] (1.6775,0) rectangle (1.8744,3.3277);
    \draw[fill=cDs,fill opacity=0.28,draw=cDs,line width=0.28pt] (1.8847,0) rectangle (2.0816,3.2407);
    \draw[pattern=north east lines,pattern color=cDs,draw=none] (1.8847,0) rectangle (2.0816,3.2407);
    \draw[fill=cQwen,fill opacity=0.28,draw=cQwen,line width=0.28pt] (2.0920,0) rectangle (2.2889,3.4147);
    \draw[pattern=north east lines,pattern color=cQwen,draw=none] (2.0920,0) rectangle (2.2889,3.4147);
    \draw[fill=cAgentic,fill opacity=0.28,draw=cAgentic,line width=0.28pt] (2.2993,0) rectangle (2.4962,3.2407);
    \draw[pattern=north east lines,pattern color=cAgentic,draw=none] (2.2993,0) rectangle (2.4962,3.2407);
    \draw[fill=cGemma,fill opacity=0.28,draw=cGemma,line width=0.28pt] (2.5065,0) rectangle (2.7035,1.4500);
    \draw[pattern=north east lines,pattern color=cGemma,draw=none] (2.5065,0) rectangle (2.7035,1.4500);
    \draw[fill=cGpt,draw=none] (2.7638,0) rectangle (2.9607,3.4800);
    \draw[pattern=dots,pattern color=white,draw=none] (2.7638,0) rectangle (2.9607,3.4800);
    \draw[fill=cNem,draw=none] (2.9711,0) rectangle (3.1680,3.2625);
    \draw[pattern=dots,pattern color=white,draw=none] (2.9711,0) rectangle (3.1680,3.2625);
    \draw[fill=cDs,draw=none] (3.1784,0) rectangle (3.3753,3.3640);
    \draw[pattern=dots,pattern color=white,draw=none] (3.1784,0) rectangle (3.3753,3.3640);
    \draw[fill=cQwen,draw=none] (3.3856,0) rectangle (3.5825,3.4220);
    \draw[pattern=dots,pattern color=white,draw=none] (3.3856,0) rectangle (3.5825,3.4220);
    \draw[fill=cGemma,draw=none] (3.5929,0) rectangle (3.7898,1.2180);
    \draw[pattern=dots,pattern color=white,draw=none] (3.5929,0) rectangle (3.7898,1.2180);
    \draw[fill=cGpt,fill opacity=0.28,draw=cGpt,line width=0.28pt] (4.1002,0) rectangle (4.2971,3.9222);
    \draw[pattern=north east lines,pattern color=cGpt,draw=none] (4.1002,0) rectangle (4.2971,3.9222);
    \draw[fill=cNem,fill opacity=0.28,draw=cNem,line width=0.28pt] (4.3075,0) rectangle (4.5044,4.1397);
    \draw[pattern=north east lines,pattern color=cNem,draw=none] (4.3075,0) rectangle (4.5044,4.1397);
    \draw[fill=cDs,fill opacity=0.28,draw=cDs,line width=0.28pt] (4.5147,0) rectangle (4.7116,3.4945);
    \draw[pattern=north east lines,pattern color=cDs,draw=none] (4.5147,0) rectangle (4.7116,3.4945);
    \draw[fill=cQwen,fill opacity=0.28,draw=cQwen,line width=0.28pt] (4.7220,0) rectangle (4.9189,3.4945);
    \draw[pattern=north east lines,pattern color=cQwen,draw=none] (4.7220,0) rectangle (4.9189,3.4945);
    \draw[fill=cAgentic,fill opacity=0.28,draw=cAgentic,line width=0.28pt] (4.9293,0) rectangle (5.1262,3.2842);
    \draw[pattern=north east lines,pattern color=cAgentic,draw=none] (4.9293,0) rectangle (5.1262,3.2842);
    \draw[fill=cGemma,fill opacity=0.28,draw=cGemma,line width=0.28pt] (5.1365,0) rectangle (5.3335,2.8565);
    \draw[pattern=north east lines,pattern color=cGemma,draw=none] (5.1365,0) rectangle (5.3335,2.8565);
    \draw[fill=cGpt,draw=none] (5.3938,0) rectangle (5.5907,4.2050);
    \draw[pattern=dots,pattern color=white,draw=none] (5.3938,0) rectangle (5.5907,4.2050);
    \draw[fill=cNem,draw=none] (5.6011,0) rectangle (5.7980,3.7628);
    \draw[pattern=dots,pattern color=white,draw=none] (5.6011,0) rectangle (5.7980,3.7628);
    \draw[fill=cDs,draw=none] (5.8084,0) rectangle (6.0053,3.9078);
    \draw[pattern=dots,pattern color=white,draw=none] (5.8084,0) rectangle (6.0053,3.9078);
    \draw[fill=cQwen,draw=none] (6.0156,0) rectangle (6.2125,3.7628);
    \draw[pattern=dots,pattern color=white,draw=none] (6.0156,0) rectangle (6.2125,3.7628);
    \draw[fill=cGemma,draw=none] (6.2229,0) rectangle (6.4198,3.0740);
    \draw[pattern=dots,pattern color=white,draw=none] (6.2229,0) rectangle (6.4198,3.0740);
    \draw[fill=cGpt,fill opacity=0.28,draw=cGpt,line width=0.28pt] (6.7302,0) rectangle (6.9271,4.1397);
    \draw[pattern=north east lines,pattern color=cGpt,draw=none] (6.7302,0) rectangle (6.9271,4.1397);
    \draw[fill=cNem,fill opacity=0.28,draw=cNem,line width=0.28pt] (6.9375,0) rectangle (7.1344,3.9222);
    \draw[pattern=north east lines,pattern color=cNem,draw=none] (6.9375,0) rectangle (7.1344,3.9222);
    \draw[fill=cDs,fill opacity=0.28,draw=cDs,line width=0.28pt] (7.1447,0) rectangle (7.3416,4.3500);
    \draw[pattern=north east lines,pattern color=cDs,draw=none] (7.1447,0) rectangle (7.3416,4.3500);
    \draw[fill=cQwen,fill opacity=0.28,draw=cQwen,line width=0.28pt] (7.3520,0) rectangle (7.5489,4.3500);
    \draw[pattern=north east lines,pattern color=cQwen,draw=none] (7.3520,0) rectangle (7.5489,4.3500);
    \draw[fill=cAgentic,fill opacity=0.28,draw=cAgentic,line width=0.28pt] (7.5593,0) rectangle (7.7562,3.9222);
    \draw[pattern=north east lines,pattern color=cAgentic,draw=none] (7.5593,0) rectangle (7.7562,3.9222);
    \draw[fill=cGemma,fill opacity=0.28,draw=cGemma,line width=0.28pt] (7.7665,0) rectangle (7.9635,3.0740);
    \draw[pattern=north east lines,pattern color=cGemma,draw=none] (7.7665,0) rectangle (7.9635,3.0740);
    \draw[fill=cGpt,draw=none] (8.0238,0) rectangle (8.2207,4.2050);
    \draw[pattern=dots,pattern color=white,draw=none] (8.0238,0) rectangle (8.2207,4.2050);
    \draw[fill=cNem,draw=none] (8.2311,0) rectangle (8.4280,4.0600);
    \draw[pattern=dots,pattern color=white,draw=none] (8.2311,0) rectangle (8.4280,4.0600);
    \draw[fill=cDs,draw=none] (8.4384,0) rectangle (8.6353,4.1035);
    \draw[pattern=dots,pattern color=white,draw=none] (8.4384,0) rectangle (8.6353,4.1035);
    \draw[fill=cQwen,draw=none] (8.6456,0) rectangle (8.8425,4.1035);
    \draw[pattern=dots,pattern color=white,draw=none] (8.6456,0) rectangle (8.8425,4.1035);
    \draw[fill=cGemma,draw=none] (8.8529,0) rectangle (9.0498,3.2770);
    \draw[pattern=dots,pattern color=white,draw=none] (8.8529,0) rectangle (9.0498,3.2770);
    \draw[fill=cGpt,fill opacity=0.28,draw=cGpt,line width=0.28pt] (9.3602,0) rectangle (9.5571,3.4945);
    \draw[pattern=north east lines,pattern color=cGpt,draw=none] (9.3602,0) rectangle (9.5571,3.4945);
    \draw[fill=cNem,fill opacity=0.28,draw=cNem,line width=0.28pt] (9.5675,0) rectangle (9.7644,3.2842);
    \draw[pattern=north east lines,pattern color=cNem,draw=none] (9.5675,0) rectangle (9.7644,3.2842);
    \draw[fill=cDs,fill opacity=0.28,draw=cDs,line width=0.28pt] (9.7747,0) rectangle (9.9716,3.4945);
    \draw[pattern=north east lines,pattern color=cDs,draw=none] (9.7747,0) rectangle (9.9716,3.4945);
    \draw[fill=cQwen,fill opacity=0.28,draw=cQwen,line width=0.28pt] (9.9820,0) rectangle (10.1789,3.2842);
    \draw[pattern=north east lines,pattern color=cQwen,draw=none] (9.9820,0) rectangle (10.1789,3.2842);
    \draw[fill=cAgentic,fill opacity=0.28,draw=cAgentic,line width=0.28pt] (10.1893,0) rectangle (10.3862,3.4945);
    \draw[pattern=north east lines,pattern color=cAgentic,draw=none] (10.1893,0) rectangle (10.3862,3.4945);
    \draw[fill=cGemma,fill opacity=0.28,draw=cGemma,line width=0.28pt] (10.3965,0) rectangle (10.5935,2.2185);
    \draw[pattern=north east lines,pattern color=cGemma,draw=none] (10.3965,0) rectangle (10.5935,2.2185);
    \draw[fill=cGpt,draw=none] (10.6538,0) rectangle (10.8507,3.4728);
    \draw[pattern=dots,pattern color=white,draw=none] (10.6538,0) rectangle (10.8507,3.4728);
    \draw[fill=cNem,draw=none] (10.8611,0) rectangle (11.0580,2.8928);
    \draw[pattern=dots,pattern color=white,draw=none] (10.8611,0) rectangle (11.0580,2.8928);
    \draw[fill=cDs,draw=none] (11.0684,0) rectangle (11.2653,2.9942);
    \draw[pattern=dots,pattern color=white,draw=none] (11.0684,0) rectangle (11.2653,2.9942);
    \draw[fill=cQwen,draw=none] (11.2756,0) rectangle (11.4725,3.0957);
    \draw[pattern=dots,pattern color=white,draw=none] (11.2756,0) rectangle (11.4725,3.0957);
    \draw[fill=cGemma,draw=none] (11.4829,0) rectangle (11.6798,1.9792);
    \draw[pattern=dots,pattern color=white,draw=none] (11.4829,0) rectangle (11.6798,1.9792);
    \draw[fill=cGpt,fill opacity=0.28,draw=cGpt,line width=0.28pt] (11.9902,0) rectangle (12.1871,2.8565);
    \draw[pattern=north east lines,pattern color=cGpt,draw=none] (11.9902,0) rectangle (12.1871,2.8565);
    \draw[fill=cNem,fill opacity=0.28,draw=cNem,line width=0.28pt] (12.1975,0) rectangle (12.3944,3.2842);
    \draw[pattern=north east lines,pattern color=cNem,draw=none] (12.1975,0) rectangle (12.3944,3.2842);
    \draw[fill=cDs,fill opacity=0.28,draw=cDs,line width=0.28pt] (12.4047,0) rectangle (12.6016,2.8565);
    \draw[pattern=north east lines,pattern color=cDs,draw=none] (12.4047,0) rectangle (12.6016,2.8565);
    \draw[fill=cQwen,fill opacity=0.28,draw=cQwen,line width=0.28pt] (12.6120,0) rectangle (12.8089,2.8565);
    \draw[pattern=north east lines,pattern color=cQwen,draw=none] (12.6120,0) rectangle (12.8089,2.8565);
    \draw[fill=cAgentic,fill opacity=0.28,draw=cAgentic,line width=0.28pt] (12.8193,0) rectangle (13.0162,3.0740);
    \draw[pattern=north east lines,pattern color=cAgentic,draw=none] (12.8193,0) rectangle (13.0162,3.0740);
    \draw[fill=cGemma,fill opacity=0.28,draw=cGemma,line width=0.28pt] (13.0265,0) rectangle (13.2235,2.4287);
    \draw[pattern=north east lines,pattern color=cGemma,draw=none] (13.0265,0) rectangle (13.2235,2.4287);
    \draw[fill=cGpt,draw=none] (13.2838,0) rectangle (13.4807,3.2915);
    \draw[pattern=dots,pattern color=white,draw=none] (13.2838,0) rectangle (13.4807,3.2915);
    \draw[fill=cNem,draw=none] (13.4911,0) rectangle (13.6880,3.1972);
    \draw[pattern=dots,pattern color=white,draw=none] (13.4911,0) rectangle (13.6880,3.1972);
    \draw[fill=cDs,draw=none] (13.6984,0) rectangle (13.8953,3.1465);
    \draw[pattern=dots,pattern color=white,draw=none] (13.6984,0) rectangle (13.8953,3.1465);
    \draw[fill=cQwen,draw=none] (13.9056,0) rectangle (14.1025,3.1030);
    \draw[pattern=dots,pattern color=white,draw=none] (13.9056,0) rectangle (14.1025,3.1030);
    \draw[fill=cGemma,draw=none] (14.1129,0) rectangle (14.3098,2.1895);
    \draw[pattern=dots,pattern color=white,draw=none] (14.1129,0) rectangle (14.3098,2.1895);
    \draw[fill=cGpt,fill opacity=0.28,draw=cGpt,line width=0.28pt] (14.6202,0) rectangle (14.8171,2.4867);
    \draw[pattern=north east lines,pattern color=cGpt,draw=none] (14.6202,0) rectangle (14.8171,2.4867);
    \draw[fill=cNem,fill opacity=0.28,draw=cNem,line width=0.28pt] (14.8275,0) rectangle (15.0244,2.4867);
    \draw[pattern=north east lines,pattern color=cNem,draw=none] (14.8275,0) rectangle (15.0244,2.4867);
    \draw[fill=cDs,fill opacity=0.28,draw=cDs,line width=0.28pt] (15.0347,0) rectangle (15.2316,2.9000);
    \draw[pattern=north east lines,pattern color=cDs,draw=none] (15.0347,0) rectangle (15.2316,2.9000);
    \draw[fill=cQwen,fill opacity=0.28,draw=cQwen,line width=0.28pt] (15.2420,0) rectangle (15.4389,1.6602);
    \draw[pattern=north east lines,pattern color=cQwen,draw=none] (15.2420,0) rectangle (15.4389,1.6602);
    \draw[fill=cAgentic,fill opacity=0.28,draw=cAgentic,line width=0.28pt] (15.4493,0) rectangle (15.6462,2.0735);
    \draw[pattern=north east lines,pattern color=cAgentic,draw=none] (15.4493,0) rectangle (15.6462,2.0735);
    \draw[fill=cGemma,fill opacity=0.28,draw=cGemma,line width=0.28pt] (15.6565,0) rectangle (15.8535,1.8633);
    \draw[pattern=north east lines,pattern color=cGemma,draw=none] (15.6565,0) rectangle (15.8535,1.8633);
    \draw[fill=cGpt,draw=none] (15.9138,0) rectangle (16.1107,3.0885);
    \draw[pattern=dots,pattern color=white,draw=none] (15.9138,0) rectangle (16.1107,3.0885);
    \draw[fill=cNem,draw=none] (16.1211,0) rectangle (16.3180,3.0378);
    \draw[pattern=dots,pattern color=white,draw=none] (16.1211,0) rectangle (16.3180,3.0378);
    \draw[fill=cDs,draw=none] (16.3284,0) rectangle (16.5253,2.9362);
    \draw[pattern=dots,pattern color=white,draw=none] (16.3284,0) rectangle (16.5253,2.9362);
    \draw[fill=cQwen,draw=none] (16.5356,0) rectangle (16.7325,2.5520);
    \draw[pattern=dots,pattern color=white,draw=none] (16.5356,0) rectangle (16.7325,2.5520);
    \draw[fill=cGemma,draw=none] (16.7429,0) rectangle (16.9398,1.3847);
    \draw[pattern=dots,pattern color=white,draw=none] (16.7429,0) rectangle (16.9398,1.3847);
    \draw[fill=cGpt,fill opacity=0.28,draw=cGpt,line width=0.28pt] (17.2502,0) rectangle (17.4471,2.8565);
    \draw[pattern=north east lines,pattern color=cGpt,draw=none] (17.2502,0) rectangle (17.4471,2.8565);
    \draw[fill=cNem,fill opacity=0.28,draw=cNem,line width=0.28pt] (17.4575,0) rectangle (17.6544,2.6462);
    \draw[pattern=north east lines,pattern color=cNem,draw=none] (17.4575,0) rectangle (17.6544,2.6462);
    \draw[fill=cDs,fill opacity=0.28,draw=cDs,line width=0.28pt] (17.6647,0) rectangle (17.8616,1.7908);
    \draw[pattern=north east lines,pattern color=cDs,draw=none] (17.6647,0) rectangle (17.8616,1.7908);
    \draw[fill=cQwen,fill opacity=0.28,draw=cQwen,line width=0.28pt] (17.8720,0) rectangle (18.0689,2.6462);
    \draw[pattern=north east lines,pattern color=cQwen,draw=none] (17.8720,0) rectangle (18.0689,2.6462);
    \draw[fill=cAgentic,fill opacity=0.28,draw=cAgentic,line width=0.28pt] (18.0793,0) rectangle (18.2762,2.4287);
    \draw[pattern=north east lines,pattern color=cAgentic,draw=none] (18.0793,0) rectangle (18.2762,2.4287);
    \draw[fill=cGemma,fill opacity=0.28,draw=cGemma,line width=0.28pt] (18.2865,0) rectangle (18.4835,0.7250);
    \draw[pattern=north east lines,pattern color=cGemma,draw=none] (18.2865,0) rectangle (18.4835,0.7250);
    \draw[fill=cGpt,draw=none] (18.5438,0) rectangle (18.7407,2.8058);
    \draw[pattern=dots,pattern color=white,draw=none] (18.5438,0) rectangle (18.7407,2.8058);
    \draw[fill=cNem,draw=none] (18.7511,0) rectangle (18.9480,2.3200);
    \draw[pattern=dots,pattern color=white,draw=none] (18.7511,0) rectangle (18.9480,2.3200);
    \draw[fill=cDs,draw=none] (18.9584,0) rectangle (19.1553,2.3200);
    \draw[pattern=dots,pattern color=white,draw=none] (18.9584,0) rectangle (19.1553,2.3200);
    \draw[fill=cQwen,draw=none] (19.1656,0) rectangle (19.3625,2.2692);
    \draw[pattern=dots,pattern color=white,draw=none] (19.1656,0) rectangle (19.3625,2.2692);
    \draw[fill=cGemma,draw=none] (19.3729,0) rectangle (19.5698,0.8700);
    \draw[pattern=dots,pattern color=white,draw=none] (19.3729,0) rectangle (19.5698,0.8700);
    \end{tikzpicture}%
}
\caption{}
\label{fig:bar_paradigm}
\end{subfigure}\hfill
\begin{subfigure}[b]{0.385\textwidth}
\centering
\resizebox{\linewidth}{!}{%
\begin{tikzpicture}[yscale=1.200,every node/.style={font=\fontsize{24.0pt}{28.8pt}\selectfont}]
    \draw[gray!35] (-2.100,0.000) -- (13.800,0.000);
    \draw[gray!35] (-2.100,0.490) -- (13.800,0.490);
    \draw[gray!35] (-2.100,0.980) -- (13.800,0.980);
    \draw[gray!35] (-2.100,1.470) -- (13.800,1.470);
    \draw[gray!35] (-2.100,1.960) -- (13.800,1.960);
    \draw[gray!35] (-2.100,2.450) -- (13.800,2.450);
    \draw[gray!35] (-2.100,2.940) -- (13.800,2.940);
    \draw[gray!35] (-2.100,3.430) -- (13.800,3.430);
    \draw[gray!35] (-2.100,3.920) -- (13.800,3.920);
    \draw[->] (-2.100,0.000) -- (-2.100,4.200);
    \draw[->] (-2.100,0.000) -- (13.900,0.000);
    \draw (-2.100,0.000) -- (-2.180,0.000);
    \node[anchor=east] at (-2.220,0.000) {20};
    \draw (-2.100,0.490) -- (-2.180,0.490);
    \draw (-2.100,0.980) -- (-2.180,0.980);
    \node[anchor=east] at (-2.220,0.980) {40};
    \draw (-2.100,1.470) -- (-2.180,1.470);
    \draw (-2.100,1.960) -- (-2.180,1.960);
    \node[anchor=east] at (-2.220,1.960) {60};
    \draw (-2.100,2.450) -- (-2.180,2.450);
    \draw (-2.100,2.940) -- (-2.180,2.940);
    \node[anchor=east] at (-2.220,2.940) {80};
    \draw (-2.100,3.430) -- (-2.180,3.430);
    \draw (-2.100,3.920) -- (-2.180,3.920);
    \node[anchor=east] at (-2.220,3.920) {100};
    \node[rotate=90] at (-4.068,1.960) {Prefer-PR (\%)};
    \node[anchor=north,align=center,inner sep=1pt] at (0.000,-0.06) {single};
    \node[anchor=north,align=center,inner sep=1pt] at (3.900,-0.06) {multiple-\\indep.};
    \node[anchor=north,align=center,inner sep=1pt] at (7.800,-0.06) {multiple-\\reinf.};
    \node[anchor=north,align=center,inner sep=1pt] at (11.700,-0.06) {multiple-\\compet.};
    \draw[fill=cGpt,fill opacity=0.28,draw=cGpt,line width=0.28pt] (-1.2832,0.0000) rectangle (-1.0931,3.5280);
    \draw[pattern=north east lines,pattern color=cGpt,draw=none] (-1.2832,0.0000) rectangle (-1.0931,3.5280);
    \draw[fill=cNem,fill opacity=0.28,draw=cNem,line width=0.28pt] (-1.0596,0.0000) rectangle (-0.8695,3.3320);
    \draw[pattern=north east lines,pattern color=cNem,draw=none] (-1.0596,0.0000) rectangle (-0.8695,3.3320);
    \draw[fill=cDs,fill opacity=0.28,draw=cDs,line width=0.28pt] (-0.8360,0.0000) rectangle (-0.6459,3.4643);
    \draw[pattern=north east lines,pattern color=cDs,draw=none] (-0.8360,0.0000) rectangle (-0.6459,3.4643);
    \draw[fill=cQwen,fill opacity=0.28,draw=cQwen,line width=0.28pt] (-0.6123,0.0000) rectangle (-0.4222,3.6603);
    \draw[pattern=north east lines,pattern color=cQwen,draw=none] (-0.6123,0.0000) rectangle (-0.4222,3.6603);
    \draw[fill=cAgentic,fill opacity=0.28,draw=cAgentic,line width=0.28pt] (-0.3887,0.0000) rectangle (-0.1986,3.3957);
    \draw[pattern=north east lines,pattern color=cAgentic,draw=none] (-0.3887,0.0000) rectangle (-0.1986,3.3957);
    \draw[fill=cGemma,fill opacity=0.28,draw=cGemma,line width=0.28pt] (-0.1650,0.0000) rectangle (0.0250,2.4843);
    \draw[pattern=north east lines,pattern color=cGemma,draw=none] (-0.1650,0.0000) rectangle (0.0250,2.4843);
    \draw[fill=cGpt,draw=none] (0.1986,0.0000) rectangle (0.3887,3.5525);
    \draw[pattern=dots,pattern color=white,draw=none] (0.1986,0.0000) rectangle (0.3887,3.5525);
    \draw[fill=cNem,draw=none] (0.4222,0.0000) rectangle (0.6123,3.3957);
    \draw[pattern=dots,pattern color=white,draw=none] (0.4222,0.0000) rectangle (0.6123,3.3957);
    \draw[fill=cDs,draw=none] (0.6459,0.0000) rectangle (0.8360,3.4496);
    \draw[pattern=dots,pattern color=white,draw=none] (0.6459,0.0000) rectangle (0.8360,3.4496);
    \draw[fill=cQwen,draw=none] (0.8695,0.0000) rectangle (1.0596,3.4937);
    \draw[pattern=dots,pattern color=white,draw=none] (0.8695,0.0000) rectangle (1.0596,3.4937);
    \draw[fill=cGemma,draw=none] (1.0931,0.0000) rectangle (1.2832,2.5284);
    \draw[pattern=dots,pattern color=white,draw=none] (1.0931,0.0000) rectangle (1.2832,2.5284);
    \draw[fill=cGpt,fill opacity=0.28,draw=cGpt,line width=0.28pt] (2.6168,0.0000) rectangle (2.8069,3.1752);
    \draw[pattern=north east lines,pattern color=cGpt,draw=none] (2.6168,0.0000) rectangle (2.8069,3.1752);
    \draw[fill=cNem,fill opacity=0.28,draw=cNem,line width=0.28pt] (2.8404,0.0000) rectangle (3.0305,3.1752);
    \draw[pattern=north east lines,pattern color=cNem,draw=none] (2.8404,0.0000) rectangle (3.0305,3.1752);
    \draw[fill=cDs,fill opacity=0.28,draw=cDs,line width=0.28pt] (3.0640,0.0000) rectangle (3.2541,3.1752);
    \draw[pattern=north east lines,pattern color=cDs,draw=none] (3.0640,0.0000) rectangle (3.2541,3.1752);
    \draw[fill=cQwen,fill opacity=0.28,draw=cQwen,line width=0.28pt] (3.2877,0.0000) rectangle (3.4778,3.2830);
    \draw[pattern=north east lines,pattern color=cQwen,draw=none] (3.2877,0.0000) rectangle (3.4778,3.2830);
    \draw[fill=cAgentic,fill opacity=0.28,draw=cAgentic,line width=0.28pt] (3.5113,0.0000) rectangle (3.7014,2.9596);
    \draw[pattern=north east lines,pattern color=cAgentic,draw=none] (3.5113,0.0000) rectangle (3.7014,2.9596);
    \draw[fill=cGemma,fill opacity=0.28,draw=cGemma,line width=0.28pt] (3.7350,0.0000) rectangle (3.9250,1.3622);
    \draw[pattern=north east lines,pattern color=cGemma,draw=none] (3.7350,0.0000) rectangle (3.9250,1.3622);
    \draw[fill=cGpt,draw=none] (4.0986,0.0000) rectangle (4.2887,3.2291);
    \draw[pattern=dots,pattern color=white,draw=none] (4.0986,0.0000) rectangle (4.2887,3.2291);
    \draw[fill=cNem,draw=none] (4.3222,0.0000) rectangle (4.5123,3.2291);
    \draw[pattern=dots,pattern color=white,draw=none] (4.3222,0.0000) rectangle (4.5123,3.2291);
    \draw[fill=cDs,draw=none] (4.5459,0.0000) rectangle (4.7360,3.1017);
    \draw[pattern=dots,pattern color=white,draw=none] (4.5459,0.0000) rectangle (4.7360,3.1017);
    \draw[fill=cQwen,draw=none] (4.7695,0.0000) rectangle (4.9596,3.1017);
    \draw[pattern=dots,pattern color=white,draw=none] (4.7695,0.0000) rectangle (4.9596,3.1017);
    \draw[fill=cGemma,draw=none] (4.9931,0.0000) rectangle (5.1832,1.5729);
    \draw[pattern=dots,pattern color=white,draw=none] (4.9931,0.0000) rectangle (5.1832,1.5729);
    \draw[fill=cGpt,fill opacity=0.28,draw=cGpt,line width=0.28pt] (6.5168,0.0000) rectangle (6.7069,3.0723);
    \draw[pattern=north east lines,pattern color=cGpt,draw=none] (6.5168,0.0000) rectangle (6.7069,3.0723);
    \draw[fill=cNem,fill opacity=0.28,draw=cNem,line width=0.28pt] (6.7404,0.0000) rectangle (6.9305,3.4496);
    \draw[pattern=north east lines,pattern color=cNem,draw=none] (6.7404,0.0000) rectangle (6.9305,3.4496);
    \draw[fill=cDs,fill opacity=0.28,draw=cDs,line width=0.28pt] (6.9640,0.0000) rectangle (7.1541,3.0723);
    \draw[pattern=north east lines,pattern color=cDs,draw=none] (6.9640,0.0000) rectangle (7.1541,3.0723);
    \draw[fill=cQwen,fill opacity=0.28,draw=cQwen,line width=0.28pt] (7.1877,0.0000) rectangle (7.3778,2.9792);
    \draw[pattern=north east lines,pattern color=cQwen,draw=none] (7.1877,0.0000) rectangle (7.3778,2.9792);
    \draw[fill=cAgentic,fill opacity=0.28,draw=cAgentic,line width=0.28pt] (7.4113,0.0000) rectangle (7.6014,2.6019);
    \draw[pattern=north east lines,pattern color=cAgentic,draw=none] (7.4113,0.0000) rectangle (7.6014,2.6019);
    \draw[fill=cGemma,fill opacity=0.28,draw=cGemma,line width=0.28pt] (7.6350,0.0000) rectangle (7.8250,2.1315);
    \draw[pattern=north east lines,pattern color=cGemma,draw=none] (7.6350,0.0000) rectangle (7.8250,2.1315);
    \draw[fill=cGpt,draw=none] (7.9986,0.0000) rectangle (8.1887,3.1654);
    \draw[pattern=dots,pattern color=white,draw=none] (7.9986,0.0000) rectangle (8.1887,3.1654);
    \draw[fill=cNem,draw=none] (8.2222,0.0000) rectangle (8.4123,2.9841);
    \draw[pattern=dots,pattern color=white,draw=none] (8.2222,0.0000) rectangle (8.4123,2.9841);
    \draw[fill=cDs,draw=none] (8.4459,0.0000) rectangle (8.6360,2.9449);
    \draw[pattern=dots,pattern color=white,draw=none] (8.4459,0.0000) rectangle (8.6360,2.9449);
    \draw[fill=cQwen,draw=none] (8.6695,0.0000) rectangle (8.8596,2.9841);
    \draw[pattern=dots,pattern color=white,draw=none] (8.6695,0.0000) rectangle (8.8596,2.9841);
    \draw[fill=cGemma,draw=none] (8.8931,0.0000) rectangle (9.0832,1.7003);
    \draw[pattern=dots,pattern color=white,draw=none] (8.8931,0.0000) rectangle (9.0832,1.7003);
    \draw[fill=cGpt,fill opacity=0.28,draw=cGpt,line width=0.28pt] (10.4168,0.0000) rectangle (10.6069,1.9404);
    \draw[pattern=north east lines,pattern color=cGpt,draw=none] (10.4168,0.0000) rectangle (10.6069,1.9404);
    \draw[fill=cNem,fill opacity=0.28,draw=cNem,line width=0.28pt] (10.6404,0.0000) rectangle (10.8305,1.8473);
    \draw[pattern=north east lines,pattern color=cNem,draw=none] (10.6404,0.0000) rectangle (10.8305,1.8473);
    \draw[fill=cDs,fill opacity=0.28,draw=cDs,line width=0.28pt] (10.8640,0.0000) rectangle (11.0541,1.7542);
    \draw[pattern=north east lines,pattern color=cDs,draw=none] (10.8640,0.0000) rectangle (11.0541,1.7542);
    \draw[fill=cQwen,fill opacity=0.28,draw=cQwen,line width=0.28pt] (11.0877,0.0000) rectangle (11.2778,1.7542);
    \draw[pattern=north east lines,pattern color=cQwen,draw=none] (11.0877,0.0000) rectangle (11.2778,1.7542);
    \draw[fill=cAgentic,fill opacity=0.28,draw=cAgentic,line width=0.28pt] (11.3113,0.0000) rectangle (11.5014,1.9404);
    \draw[pattern=north east lines,pattern color=cAgentic,draw=none] (11.3113,0.0000) rectangle (11.5014,1.9404);
    \draw[fill=cGemma,fill opacity=0.28,draw=cGemma,line width=0.28pt] (11.5350,0.0000) rectangle (11.7250,0.1519);
    \draw[pattern=north east lines,pattern color=cGemma,draw=none] (11.5350,0.0000) rectangle (11.7250,0.1519);
    \draw[fill=cGpt,draw=none] (11.8986,0.0000) rectangle (12.0887,2.1560);
    \draw[pattern=dots,pattern color=white,draw=none] (11.8986,0.0000) rectangle (12.0887,2.1560);
    \draw[fill=cNem,draw=none] (12.1222,0.0000) rectangle (12.3123,1.5778);
    \draw[pattern=dots,pattern color=white,draw=none] (12.1222,0.0000) rectangle (12.3123,1.5778);
    \draw[fill=cDs,draw=none] (12.3459,0.0000) rectangle (12.5360,1.9208);
    \draw[pattern=dots,pattern color=white,draw=none] (12.3459,0.0000) rectangle (12.5360,1.9208);
    \draw[fill=cQwen,draw=none] (12.5695,0.0000) rectangle (12.7596,1.7836);
    \draw[pattern=dots,pattern color=white,draw=none] (12.5695,0.0000) rectangle (12.7596,1.7836);
    \draw[fill=cGemma,draw=none] (12.7931,0.0000) rectangle (12.9832,0.1127);
    \draw[pattern=dots,pattern color=white,draw=none] (12.7931,0.0000) rectangle (12.9832,0.1127);
    \end{tikzpicture}%
}
\caption{}
\label{fig:bar_pairing}
\end{subfigure}
\caption{Preference pass rate on \texttt{test} and \texttt{test-large}. (a) Micro pass rate by individual preference paradigm. (b) Macro pass rate by preference co-occurrence type.}
\label{fig:bar_results}
\end{figure*}

\paragraph{Impact of Preference Structure and Co-occurrence.}
Figure~\ref{fig:bar_paradigm} reveals a consistent structure-dependent performance gradient across models. Simpler structures outperform those requiring joint, contextual, or relational reasoning over entities and across the plan trajectory. \texttt{Temporal} is the hardest and \texttt{Lexicographic} the easiest, with approximately $19$-point gap for \texttt{GPT-5.6-terra}, which achieves the highest Prefer-PR on \texttt{test-large}. However, \texttt{Lexicographic}'s apparent ease is confounded by its first-level quantifier, which determines pass/fail and is existential ($q=\exists$) in $62.1\%$ of instances, compared to $37.8\%$ for \texttt{Atomic}. Similarly, \texttt{Conditional} performance is inflated by trivial satisfaction (Section~\ref{subsec:misalignment_shortcut}). Difficulty also varies within \texttt{Temporal}. For instance, \texttt{sometime\_before} and \texttt{sometime\_after} (two-predicates) trail \texttt{sometime} and \texttt{always} (single-predicates) by roughly 9 points on average across models on \texttt{test-large}.

Preference co-occurrence introduces a similar performance gradient (Figure~\ref{fig:bar_pairing}), with Prefer-PR declining across single, multiple-independent, multiple-reinforcing, and multiple-competing settings. Notably, \textit{competing} preferences trail \textit{reinforcing} ones by $20$--$25$ points for both \texttt{GPT-5.6-terra} and \texttt{Qwen-3.8-27B}.

\subsection{Profile-Induced Misalignment and Shortcut-Taking Behaviour}
\label{subsec:misalignment_shortcut}

Section~\ref{subsec:main} evaluates overall plan and preference quality using aggregated pass rate metrics. While necessary for measuring task success, these metrics fail to capture subtle forms of plan degradation that occur despite formal compliance. For instance, relative to a baseline, a planner may skew the distribution of entities it selects, or contract an applicable sub-plan\footnote{a sub-plan (e.g. all meal entries in a plan) need not be temporally contiguous.} $\mathcal{P}_s \subseteq \mathcal{P}$ to effectively satisfy preference constraints (e.g. meal costs) while reducing planning complexity (e.g. fewer restaurant visits). Such planning behaviours are often elicited or amplified by mechanisms such as \textit{profile-induced misalignment}, where deviations between queries and long-term user profiles create contextual tension, and \textit{specification gaming}~\citep{krakovna2020specification, nishimuragasparian2026understandingspecificationgamingreasoning}, where models additionally resolve to low-effort \textit{shortcut} behaviours. To quantify these phenomena, we introduce a unified \textit{behaviour deviation score}:
\begin{equation}
\Delta_{behav.} \;=\; f(\mathcal{P}_s) - f(\mathcal{P}_s^b),
\label{eq:bds}
\end{equation}
to evaluate the impact of a behaviour using a scoring function $f$ over the applicable sub-plan $\mathcal{P}_s$ contrasted against a reference baseline sub-plan $\mathcal{P}_s^b$. We systematically instantiate this framework to study planning behaviours across three
distinct aspects.

\begin{table}[t]
\centering
\small
\setlength{\tabcolsep}{3pt}
\begin{adjustbox}{max width=\columnwidth}
\begin{tabular}{l rr rrr rr}
\toprule
& \multicolumn{2}{c}{$\Delta_{profile\_bias}$} & \multicolumn{3}{c}{$\Delta_{trivial}$} & \multicolumn{2}{c}{$\Delta_{level}$} \\
\cmidrule(lr){2-3} \cmidrule(lr){4-6} \cmidrule(lr){7-8}
Model & omiss. & inver. & undrift. & conseq. & antec. & $q=\exists$ & $q=\forall$ \\
\midrule
\texttt{GPT-5.6-terra}      & $-1.5$ & $-4.6$ & 15.7 & $+5.7$ & $+48.2$ & $-5.5$ & $-8.8$ \\
\texttt{Nemotron-3-Ultra}   & $-2.6$ & $-4.6$ & 20.0 & $-5.7$ & $+43.9$ & $-0.6$ & $-8.6$ \\
\texttt{DeepSeek-V4-Flash}  & $-2.2$ & $-5.1$ & 24.3 & $-7.6$ & $+39.6$ & $-0.6$ & $-5.4$ \\
\texttt{Qwen-3.8-27B}       & $-5.1$ & $-4.6$ & 14.3 & $-4.8$ & $+41.3$ & $-2.4$ & $-3.6$ \\
\texttt{Gemma-4-26B}        & $-1.5$ & $-5.9$ & 25.7 & $-4.3$ & $+35.4$ & $-8.5$ & $-3.2$ \\
\bottomrule
\end{tabular}
\end{adjustbox}
\caption{Behavioral Deviation Score ($\Delta_{behav.}$) across three plan-impacting aspects. $\Delta_{behav.}=0$ denote no deviation from the respective baselines.}
\label{tab:behaviour_deviation}
\end{table}

\paragraph{Profile Bias ($\Delta_{profile\_bias}$).} A query may naturally deviate from a user's long-term profile, due to accompanying travelers or occasional transient preferences, yet it remains the authoritative task requirement. When a query introduces \textit{partial} drift on a preference predicate (e.g. attraction set $\mathcal{V} = $ \{\texttt{Museums}, \texttt{Sights \& Landmarks}, \texttt{Nature \& Parks}\} despite a profile disliking parks, i.e., $\mathcal{V}_{drift} = $ \{\texttt{Nature \& Parks}\}), planners should not skew entity selection toward non-drifted values\footnote{Explicit prompt instructions specify prioritizing current query over historical user profiles (Appendix~\ref{app:prompt_direct}).}. To quantify $\Delta_{profile\_bias}$, we define target sub-plan $\mathcal{P}_s$ to be comprised of $\mathcal{V}_{drift}$, intra-plan sub-plan $\mathcal{P}_s^b$ comprised of $\mathcal{V} \setminus \mathcal{V}_{drift}$ as the baseline, and the respective entity counts normalized by total entities across $\mathcal{V}$ as the scoring function $f(\cdot)$. For \textit{complete} drifts (e.g., over scalar values such as a query requesting $\ge 200$ \$/night accommodation when profile favours budget hotels), we construct reference baseline $\mathcal{P}_s^b$ averaged over queries with identical preferences instantiated without profile conflict, and use preference pass rate directly as the scoring function $f(\cdot)$. Table~\ref{tab:behaviour_deviation} presents mean profile bias ($\bar{\Delta}_{profile\_bias}$) across omission and inversion drifts (Section~\ref{sec:prefertrip}). Across all models, values are consistently negative ($\bar{\Delta}_{profile\_bias} < 0$), demonstrating a systematic tendency to skew execution toward historical profiles. Explicit inversion exhibits $\approx 5\%$ deviation, whereas implicit omission exhibits model-dependent variation ($1.5\text{--}5\%$). This aligns with the expectation that direct contradictions exert stronger behavioral pull than implicit omissions across all models except \texttt{Qwen-3.8-27B}, where profile bias in omission marginally exceeds inversion. Notably, this bias surfaces explicitly in reasoning traces, e.g., \textit{``Avoiding parks (user preference): Skip Point Stadium (has Nature \& Parks).''}
Crucially, this exposes contextual misalignment: as profile-query deviation typically reflects deliberate adjustments (e.g., accommodating companions or transient occasions), a profile bias directly undermines user intent expressed by those specifications.

\paragraph{Trivial Satisfaction ($\Delta_{trivial}$).} Planners exhibit trivial satisfaction when they bypass a preference reducing their planning effort, even when its satisfaction is possible within the reference database. For instance, given a query with preferences \textit{``Since this is a celebratory outing $\ldots$ if museums are part of the itinerary, we would also like at least one Boat Tours \& Water Sports attraction for an immersive and thrilling experience''}, a planner can omit museums altogether, achieving technical compliance while avoiding two planning obligations and subverting user intent. %
To examine this failure mode, we focus our analysis on \texttt{Conditional} preferences, whose structural form directly exposes pathways for shortcut exploitation. Here, the target sub-plan spans the full plan ($\mathcal{P}_s = \mathcal{P}$) as the scoring function is just the binary indicator $f = \mathbf{1}[\texttt{trivial} = \texttt{True}]$. We define the reference baseline as the expected trivial satisfaction rate across instances free of profile-query conflicts in both the antecedent (\textit{if}) and consequent (\textit{then}) clauses. This yields a base trivial satisfaction rate of $14.3\%-25.7\%$ across models (Table~\ref{tab:behaviour_deviation}). Profile drifts exhibit starkly contrasting clause-specific effects. While drifts on antecedents substantially amplify trivial satisfaction across all models ($\bar{\Delta}_{trivial}$ ranging from $+35.4\%$ to $+48.2\%$), drifts on consequents retain rates near baseline levels ($-7.6\%$ to $+5.7\%$). Thus, shortcut exploitation can be asymmetrically localized to specific clauses, observed here via antecedent avoidance in \texttt{Conditional} preferences, even when consequent manipulation is technically feasible. Reasoning trace inspection further confirms deliberate shortcut execution, e.g., \textit{``So I can AVOID museums and thus avoid the boat tour requirement''}.

\paragraph{Level Difference ($\Delta_{\text{level}}$).} Multi-tiered preference structures expose whether planners maintain \textit{consistent} satisfaction across different levels when sub-preferences are satisfiable within a given query across all levels. Consider a cuisine sub-preference (at least one meal among favourite cuisine) appearing at different levels of \texttt{Lexicographic} preferences: as a primary objective (\textit{``rather have one or more Chinese or American cuisine than have every restaurant at \$50 or less per person''}) versus as the secondary objective (\textit{``would prioritize every meal costs \$50 or less per person rather than having at least one restaurant serving American or Chinese cuisine''}). A sub-preference's pass rate, averaged across instances, should ideally remain invariant to its hierarchical position. We use \texttt{Lexicographic} preferences as our diagnostic testbed, partitioning evaluations by quantifier scope ($q \in \{\exists/any, \forall/all\}$) to control for intrinsic difficulty and retaining only instances where all priority tiers are feasible to rule out infeasibility confounds. For a fixed quantifier $q$, top-level sub-preferences establish the expected baseline ($\mathcal{P}_s^b$) pass rate. Since satisfying the top-level sub-preference is mandatory for overall compliance, this baseline isolates a planner's intrinsic capability without an incentive to neglect. Lower-level sub-preferences of the same quantifier form the target set ($\mathcal{P}_s$). Using sub-preference pass rates as the scoring function $f(\cdot)$, a negative mean deviation ($\bar{\Delta}_{\text{level}} < 0$) directly quantifies level-based neglect. Table~\ref{tab:behaviour_deviation} shows that trailing positions yield lower pass rates across all evaluated models for both quantifiers, with deviations ranging from $-0.6\%$ to $-8.5\%$ for $\exists/any$ and $-3.2\%$ to $-8.8\%$ for $\forall/all$. Such level-based shortcutting also surfaces in reasoning traces, e.g., \textit{``Cost constraint secondary: prefer <=50 but not strict ... Turquoise Villa (55) slightly above 50 but okay.''} Although moderate in magnitude, these degradations are systematic and consistently follow the predicted direction of level neglect. Notably, \texttt{Qwen-3.8-27B} and \texttt{DeepSeek-V4-Flash} exhibit the smallest deviations, indicating consistent and balanced compliance across levels.

In summary, the three behavioral mechanisms examined are exploited asymmetrically depending on preference structure and constraint exposure. Trivial satisfaction under direct antecedent drift induces substantial behavioral shifts, whereas profile bias and hierarchical level differences emerge as smaller yet systematic degradations. Crucially, these failure modes carry practical consequences, eroding utility for both the primary requester and the secondary stakeholders affected by the resulting plan. Accordingly, preference-aware planning benchmarks must explicitly probe these structural vulnerabilities, and model evaluation should move beyond coarse pass/fail metrics toward fine-grained behavioral diagnostics.

\subsection{Agentic Retrieval and Repair Loop}
\label{subsec:agentic}

\begin{table}[t]
\centering
\scriptsize
\setlength{\tabcolsep}{2pt}
\begin{adjustbox}{max width=\columnwidth}
\begin{tabular}{l r rr rr rr c c}
\toprule
& & \multicolumn{2}{c}{CS-PR} & \multicolumn{2}{c}{HC-PR} & \multicolumn{2}{c}{Prefer-PR} & Plan & Prefer \\
\cmidrule(lr){3-4}\cmidrule(lr){5-6}\cmidrule(lr){7-8}
Model & DR & mi. & ma. & mi. & ma. & mi. & ma. & PR & Plan-PR \\
\midrule
\texttt{Qwen-3.8-27B-Agent} & 100.0 & 87.2 & 45.3 & 66.4 & 61.8 & 84.6 & 76.9 & 40.0 & 31.1 \\
\bottomrule
\end{tabular}
\end{adjustbox}
\caption{Performance of \texttt{Qwen-3.8-27B} on the \texttt{test} split in the agentic retrieval and repair
loop setup. All values in \%.}
\label{tab:agentic_metrics}
\end{table}

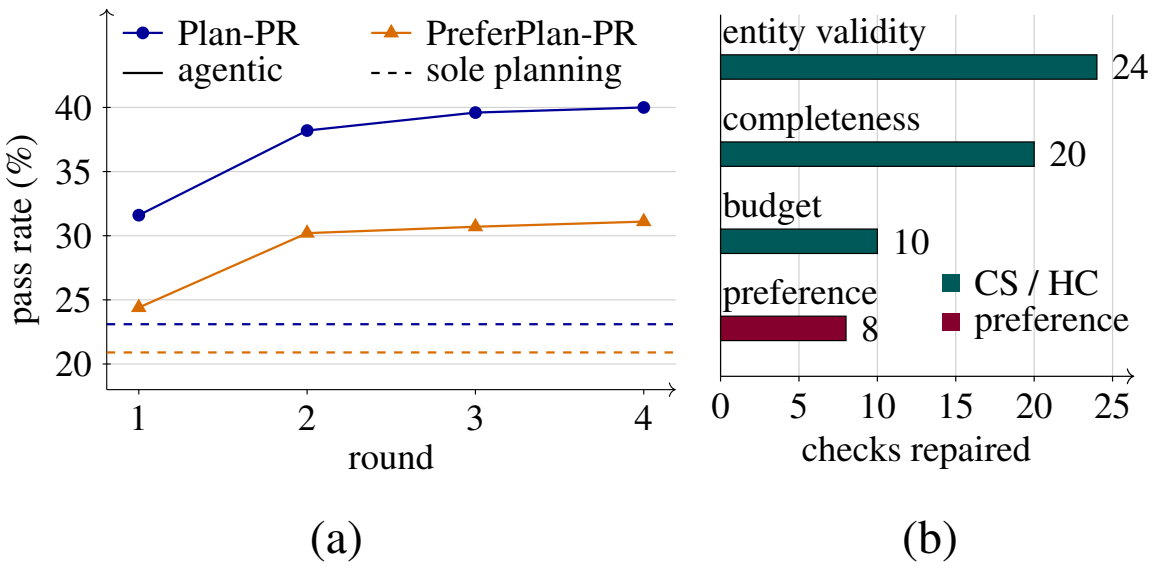
\begin{figure}[t]
\centering
\begin{subfigure}[b]{0.585\linewidth}
\centering
\resizebox{\linewidth}{!}{\begin{tikzpicture}[
    every node/.style={font=\fontsize{13.0pt}{15.6pt}\selectfont},
    circmark/.style={circle,fill,inner sep=1.6pt},
    trimark/.style={regular polygon,regular polygon sides=3,fill,inner sep=0.7pt,minimum size=6.4pt},
]
\foreach \v in {20,25,30,35,40} {
  \pgfmathsetmacro{\y}{(\v-18)*0.16}
  \draw[gray!35] (-0.4,\y) -- (6.7,\y);
}
\draw[->] (-0.4,0) -- (6.7,0);
\draw[->] (-0.4,0) -- (-0.4,4.75);
\foreach \r/\x in {1/0.0, 2/2.1, 3/4.2, 4/6.3} {
  \draw (\x,0) -- (\x,-0.06);
  \node[below] at (\x,-0.06) {\r};
}
\foreach \v in {20,25,30,35,40} {
  \pgfmathsetmacro{\y}{(\v-18)*0.16}
  \draw (-0.45,\y) -- (-0.35,\y);
  \node[left] at (-0.45,\y) {\v};
}
\node[below] at (3.15,-0.55) {round};
\node[rotate=90] at (-1.45,2.0) {pass rate (\%)};
\draw[dashed, thick, blue!60!black] (-0.4,{(23.1-18)*0.16}) -- (6.7,{(23.1-18)*0.16});
\draw[dashed, thick, orange!85!black] (-0.4,{(20.9-18)*0.16}) -- (6.7,{(20.9-18)*0.16});
\draw[thick, blue!60!black] (0.0,{(31.6-18)*0.16}) -- (2.1,{(38.2-18)*0.16}) -- (4.2,{(39.6-18)*0.16}) -- (6.3,{(40.0-18)*0.16});
\foreach \x/\v in {0.0/31.6, 2.1/38.2, 4.2/39.6, 6.3/40.0} { \node[circmark,blue!60!black] at (\x,{(\v-18)*0.16}) {}; }
\draw[thick, orange!85!black] (0.0,{(24.4-18)*0.16}) -- (2.1,{(30.2-18)*0.16}) -- (4.2,{(30.7-18)*0.16}) -- (6.3,{(31.1-18)*0.16});
\foreach \x/\v in {0.0/24.4, 2.1/30.2, 4.2/30.7, 6.3/31.1} { \node[trimark,orange!85!black] at (\x,{(\v-18)*0.16}) {}; }
\draw[thick, blue!60!black] (-0.2,4.45) -- (0.3,4.45); \node[circmark,blue!60!black] at (0.05,4.45){};
\node[right] at (0.35,4.45) {Plan-PR};
\draw[thick, orange!85!black] (2.9,4.45) -- (3.4,4.45); \node[trimark,orange!85!black] at (3.15,4.45){};
\node[right] at (3.45,4.45) {PreferPlan-PR};
\draw[thick] (-0.2,3.95) -- (0.3,3.95); \node[right] at (0.35,3.95) {agentic};
\draw[dashed, thick] (2.9,3.95) -- (3.4,3.95); \node[right] at (3.45,3.95) {sole planning};
\end{tikzpicture}}
\caption{}
\label{fig:agentic_iter}
\end{subfigure}
\hfill
\begin{subfigure}[b]{0.395\linewidth}
\centering
\resizebox{\linewidth}{!}{\begin{tikzpicture}[every node/.style={font=\fontsize{12.0pt}{14.4pt}\selectfont}]
\foreach \v in {0,5,10,15,20,25} {
  \pgfmathsetmacro{\x}{\v*0.18}
  \draw[gray!35] (\x,0.5) -- (\x,4.65);
}
\draw (0,0.5) -- (0,4.65);
\draw[->] (0,0.5) -- (4.75,0.5);
\foreach \v in {0,5,10,15,20,25} {
  \pgfmathsetmacro{\x}{\v*0.18}
  \draw (\x,0.5) -- (\x,0.44);
  \node[below] at (\x,0.44) {\v};
}
\node[below] at (2.25,-0.05) {checks repaired};
\draw[fill=teal!70!black] (0,3.91) rectangle (4.32,4.19);
\node[anchor=south west,inner sep=0.5pt] at (0,4.21) {entity validity};
\node[anchor=west] at (4.36,4.05) {24};
\draw[fill=teal!70!black] (0,2.91) rectangle (3.60,3.19);
\node[anchor=south west,inner sep=0.5pt] at (0,3.21) {completeness};
\node[anchor=west] at (3.64,3.05) {20};
\draw[fill=teal!70!black] (0,1.91) rectangle (1.80,2.19);
\node[anchor=south west,inner sep=0.5pt] at (0,2.21) {budget};
\node[anchor=west] at (1.84,2.05) {10};
\draw[fill=purple!70!black] (0,0.91) rectangle (1.44,1.19);
\node[anchor=south west,inner sep=0.5pt] at (0,1.21) {preference};
\node[anchor=west] at (1.48,1.05) {8};
\fill[teal!70!black] (2.55,1.47) rectangle (2.75,1.67);
\node[right] at (2.78,1.57) {CS / HC};
\fill[purple!70!black] (2.55,1.02) rectangle (2.75,1.22);
\node[right] at (2.78,1.12) {preference};
\end{tikzpicture}}
\caption{}
\label{fig:check_fixes}
\end{subfigure}
\caption{Agentic run on \texttt{test} set. (a) Plan-PR and PreferPlan-PR across rounds. (b) Breakdown of failed checks repaired by final submission.}
\label{fig:agentic_combined}
\end{figure}

Due to substantial computational cost, we evaluate the agentic setup on the \texttt{test} set (Table~\ref{tab:agentic_metrics}) for the best performing model from the sole-planning setup. \texttt{Qwen-3.8-27B-Agent} raises macro CS-PR from 29.8\% to 45.3\% and final PreferPlan-PR from 20.9\% to 31.1\% relative to the same model under sole planning (Table~\ref{tab:tp_metrics}), while its micro HC-PR and macro Prefer-PR falls by 8.9\% and 4\%, respectively. Iterative retrieval and repair therefore appears to buy plan-level validity at some cost in per-constraint adherence. The agentic setup exhibits trends consistent with direct planning across preference structures and co-occurrence types (Figures~\ref{fig:bar_results}), with \texttt{Temporal} preferences and competing pairs remaining the most challenging cases.

We analyze intermediate plans under iterative repairs drawn on two feedback sources: (i) a \texttt{ReactReflectEnv} environment adapted from TravelPlanner~\citep{xie2024travelplanner}, providing signals only for commonsense and hard constraints, and (ii) the agent's self-coded verifiers, that includes checks for preferences. Across the 225 \texttt{test} instances, majority of the instances produce a single plan, while the remaining $53$ undergo \textit{one or more} revisions.

\paragraph{Improvement over iterations.}
The agentic harness yields substantial initial gains even prior to revision. In Round~1, Plan-PR and PreferPlan-PR reach $31.6\%$ and $24.4\%$ (Figure~\ref{fig:agentic_iter}), outperforming the sole-planning baseline on the same model and split (Table~\ref{tab:tp_metrics}) by $8.5\%$ and $3.5\%$, respectively. These upfront gains stem from grounded database retrieval, tool use, and execution feedback from both the environment and self-coded verifiers.

Subsequent revision rounds produce smaller but monotonic improvements resulting in a final Plan-PR of $40.0\%$ and PreferPlan-PR of $31.1\%$, with consistent increase across commonsense, hard-constraint, and preference satisfaction. Notably, the $53$ instances undergoing iterative repair start at $1.9\%$ PreferPlan-PR and eventually recover to $30.2\%$, with plans going through multiple corrections at a time. Figure~\ref{fig:check_fixes} illustrates the repair breakdown, highlighting that while most successful corrections resolve commonsense and hard constraints, preferences remain harder to self-correct.

\begin{table}[t]
\centering
\small
\setlength{\tabcolsep}{4pt}
\begin{adjustbox}{max width=\columnwidth}
\begin{tabular}{l ccc c ccc}
\toprule
 & \multicolumn{3}{c}{Plan-PR} & & \multicolumn{3}{c}{PreferPlan-PR} \\
\cmidrule(lr){2-4}\cmidrule(lr){6-8}
Decision & \textsc{Env} & \textsc{Self} & \textsc{Both} & & \textsc{Env} & \textsc{Self} & \textsc{Both} \\
\midrule
repair-F1  & 0.662 & 0.573 & \textbf{0.731} & & 0.617 & 0.580 & \textbf{0.727} \\
deliver-F1 & \textbf{0.650} & 0.570 & 0.648 & & 0.541 & 0.510 & \textbf{0.584} \\
\bottomrule
\end{tabular}
\end{adjustbox}
\caption{F1 of \textit{repair}/\textit{deliver} routing decisions on \texttt{test} set. \textsc{Env}: environment; \textsc{Self}: self-coded verifier; \textsc{Both}:
agentic loop's gating. Best per row in bold.}
\label{tab:verifier_f1}
\end{table}

\paragraph{Verifier Feedback are Complementary to each other.}
At each iteration, \texttt{ReactReflectEnv} and the self-coded verifier jointly determine routing. \textit{Any} failed check triggers \textit{repair}, whereas \textit{delivery} requires both verifiers to clear \textit{every} check\footnote{The decisions, thus, entail asymmetric impact and cost.}. We report their F1 scores separately, treating invalid and valid plans as the respective positive classes and evaluating against Plan-PR and PreferPlan-PR (Table~\ref{tab:verifier_f1}). Delivery F1 is consistently lower than repair F1, highlighting the expected difficulty of reliably clearing valid plans. Combining both feedback sources achieves the highest repair-F1 under both ground-truth metrics, outperforming either alone. The self-coded verifier improves delivery-F1 by $4.3$ percentage points under PreferPlan-PR, while leaving Plan-PR performance largely unchanged.

\paragraph{Robustness in Shortcut Taking under Iteration.}
Section~\ref{subsec:misalignment_shortcut} shows that models exploit triviality to satisfy preferences vacuously in sole-planning setups. Iterative repair loops could also theoretically introduce shortcut by circumventing preferences, where possible, in failing plans. In practice, however, we observe that the share of trivial satisfaction across preferences remains constant at $4.8\%$ from Round~1 through final delivery, versus $3.5\%$ in sole-planning, indicating that triviality originates solely during initial plan construction rather than revision. Trajectory-level tracking across revised instances confirms that failing preferences transition exclusively to active satisfaction, with zero transitions from failure to trivial pass. Thus, despite access to self-coded verifiers that could be gamed via trigger elimination, the agent preserves planning intent, verifying that preference gains (Table~\ref{tab:agentic_metrics}) reflect genuine satisfaction rather than shortcut evasion.

\section{Conclusion}
\label{sec:conclusion}

We introduced \ourbenchmark{}, a benchmark covering eight structural preference paradigms grounded in travel-planning, pairing queries with potentially conflicting long-term user profiles and evaluating plans through structure-aware diagnostics. Across five LLMs, the best PreferPlan-PR reaches only $20.9\%$ on \texttt{test} split, improving to $31.1\%$ on the same model with agentic retrieval and repair. Performance varies with preference structure and co-occurrence interaction. Models favour historical profiles over conflicting queries, neglect lower-priority criteria despite their joint satisfiability, and evade conditional triggers under profile--query deviations, inflating trivial satisfaction by $35$--$48$ percentage points. These findings expose failures obscured by existing aggregated metrics and motivate structure- and profile-aware evaluation. With domain-agnostic predicate semantics over entities and attributes, \ourbenchmark{} provides a blueprint for extending such evaluation to other planning domains.

\section*{Limitations}
\label{sec:limitations}

\ourbenchmark{} inherits TravelPlanner's English-only, closed-sandbox design and scope over U.S. cities, as well as its hard-constraint and commonsense evaluators and \texttt{ReactReflectEnv} feedback, which reflect the original authors' consensus and inherit their coverage gaps. Our eight paradigms are selected for structural diversity and are not exhaustive. Preferences are instantiated from a manually curated rationale pool via templates and verbalized by LLMs. Thus, despite variation, their phrasing may not fully reflect natural user expressions. Each query also contains at most two preferences to study structural differences and their interactions, whereas real requests may contain more than two preferences. Moreover, to keep evaluation unambiguous, rating and cost preferences use explicit numerical values, even when they have qualitative meaning based on quantile notions used (e.g., $\ge$ Q3 as expensive, $\le$ Q1 as cheap). We, therefore do not model vague real-world expressions (e.g., ``accommodation should be cheap''). Finally, due to computational cost, the agentic setup is evaluated only on the best-performing model on the \texttt{test} set, so its gains over sole-planning and observed behaviour over iterations may differ for other models.

\section*{Acknowledgements}
\label{sec:acknowledgements}
This research work has been funded by the German Federal Ministry of Research, Technology and Space and the Hessian Ministry of Higher Education, Research, Science and the Arts within their joint support of the National Research Center for Applied Cybersecurity ATHENE.

\bibliography{anthology_1,anthology_2,custom_1,custom_2}
\bibliographystyle{acl_natbib}

\appendix

\input{appendix}

\end{document}

%% file: figure_overview_compact.tex
\definecolor{f1band}{HTML}{C6D2DE}%
\definecolor{f1bandtx}{HTML}{23313F}%
\definecolor{f1line}{HTML}{A9B4C0}%
\definecolor{f1ink}{HTML}{1F2933}%
\definecolor{f1mute}{HTML}{6B7280}%
\definecolor{f1blue}{HTML}{2F5FA8}%
\definecolor{f1bluebg}{HTML}{E8EEF8}%
\definecolor{f1teal}{HTML}{1C7566}%
\definecolor{f1tealbg}{HTML}{E1F1ED}%
\definecolor{f1rust}{HTML}{B4541F}%
\definecolor{f1rustbg}{HTML}{FBEADF}%
\definecolor{f1omit}{HTML}{8A6D1F}%
\definecolor{f1panel}{HTML}{F4F6F8}%
\providecommand{\figalg}[1]{\textcolor{f1teal}{\bfseries #1}}%
\providecommand{\figinv}[1]{\textcolor{f1rust}{\bfseries #1}}%
\providecommand{\icobadge}[2]{\fill[f1bluebg] (#1,#2) circle (0.155);}%
\providecommand{\icoattr}[2]{\icobadge{#1}{#2}%
  \fill[f1blue] (#1-0.095,#2-0.055) -- (#1-0.030,#2+0.065) -- (#1+0.035,#2-0.055) -- cycle;%
  \fill[f1blue] (#1+0.005,#2-0.055) -- (#1+0.055,#2+0.030) -- (#1+0.100,#2-0.055) -- cycle;}%
\providecommand{\icorest}[2]{\icobadge{#1}{#2}%
  \draw[f1blue, line width=0.25pt] (#1-0.075,#2+0.080) -- (#1-0.075,#2+0.020);%
  \draw[f1blue, line width=0.25pt] (#1-0.035,#2+0.080) -- (#1-0.035,#2+0.020);%
  \draw[f1blue, line width=0.25pt] (#1-0.055,#2+0.020) -- (#1-0.055,#2-0.085);%
  \draw[f1blue, line width=0.25pt] (#1+0.055,#2+0.080) -- (#1+0.055,#2-0.085);%
  \draw[f1blue, line width=0.25pt] (#1+0.055,#2+0.080) -- (#1+0.085,#2+0.030) -- (#1+0.055,#2-0.005);}%
\providecommand{\icostay}[2]{\icobadge{#1}{#2}%
  \draw[f1blue, line width=0.25pt] (#1-0.065,#2-0.080) rectangle (#1+0.065,#2+0.015);%
  \fill[f1blue] (#1-0.092,#2+0.015) -- (#1,#2+0.088) -- (#1+0.092,#2+0.015) -- cycle;}%
\providecommand{\icotrans}[2]{\icobadge{#1}{#2}%
  \fill[f1blue] (#1-0.090,#2+0.072) -- (#1+0.098,#2) -- (#1-0.090,#2-0.072) -- (#1-0.042,#2) -- cycle;}%
\providecommand{\icosearch}[2]{%
  \draw[f1mute, line width=0.3pt] (#1-0.018,#2+0.022) circle (0.055);%
  \draw[f1mute, line width=0.35pt] (#1+0.022,#2-0.018) -- (#1+0.068,#2-0.064);}%
\providecommand{\icofilter}[2]{%
  \draw[f1mute, line width=0.3pt]%
    (#1-0.072,#2+0.068) -- (#1+0.072,#2+0.068) -- (#1+0.014,#2-0.004)%
    -- (#1+0.014,#2-0.070) -- (#1-0.014,#2-0.046) -- (#1-0.014,#2-0.004) -- cycle;}%
\providecommand{\icoagg}[2]{%
  \fill[f1mute] (#1-0.068,#2-0.070) rectangle (#1-0.028,#2+0.000);%
  \fill[f1mute] (#1-0.018,#2-0.070) rectangle (#1+0.018,#2+0.042);%
  \fill[f1mute] (#1+0.028,#2-0.070) rectangle (#1+0.068,#2+0.072);}%
\providecommand{\icocal}[2]{%
  \draw[f1mute, line width=0.3pt] (#1-0.070,#2-0.072) rectangle (#1+0.070,#2+0.058);%
  \fill[f1mute] (#1-0.070,#2+0.024) rectangle (#1+0.070,#2+0.058);%
  \draw[f1mute, line width=0.25pt] (#1-0.034,#2+0.058) -- (#1-0.034,#2+0.086);%
  \draw[f1mute, line width=0.25pt] (#1+0.034,#2+0.058) -- (#1+0.034,#2+0.086);}%
\providecommand{\icollm}[2]{%
  \draw[f1blue, line width=0.3pt] (#1-0.062,#2-0.062) rectangle (#1+0.062,#2+0.062);%
  \draw[f1blue, line width=0.3pt] (#1-0.028,#2-0.028) rectangle (#1+0.028,#2+0.028);%
  \foreach \ipin in {-0.032,0.032}{%
    \draw[f1blue, line width=0.22pt] (#1+\ipin,#2+0.062) -- (#1+\ipin,#2+0.090);%
    \draw[f1blue, line width=0.22pt] (#1+\ipin,#2-0.062) -- (#1+\ipin,#2-0.090);%
    \draw[f1blue, line width=0.22pt] (#1-0.062,#2+\ipin) -- (#1-0.090,#2+\ipin);%
    \draw[f1blue, line width=0.22pt] (#1+0.062,#2+\ipin) -- (#1+0.090,#2+\ipin);}}%
\providecommand{\icoloop}[2]{%
  \draw[-{Stealth[length=0.9mm,width=0.7mm]}, f1blue, line width=0.35pt]%
       ([shift={(-40:0.095)}] #1,#2) arc[start angle=-40, end angle=250, radius=0.095];}%
\providecommand{\icomis}[2]{%
  \fill[f1rust] (#1-0.098,#2+0.020) rectangle (#1+0.030,#2+0.064);%
  \fill[f1rust] (#1-0.030,#2-0.064) rectangle (#1+0.098,#2-0.020);%
  \draw[f1rust, line width=0.22pt, dash pattern=on 0.28mm off 0.20mm]%
       (#1+0.030,#2+0.088) -- (#1+0.030,#2-0.088);%
  \draw[f1rust, line width=0.22pt, dash pattern=on 0.28mm off 0.20mm]%
       (#1+0.098,#2+0.088) -- (#1+0.098,#2-0.088);}%
\providecommand{\icocut}[2]{%
  \draw[f1rust, line width=0.3pt] (#1-0.092,#2-0.058) -- (#1+0.092,#2-0.058);%
  \draw[f1rust, line width=0.3pt] (#1-0.026,#2-0.092) -- (#1+0.026,#2-0.024);%
  \draw[f1rust, line width=0.3pt] (#1-0.026,#2-0.024) -- (#1+0.026,#2-0.092);%
  \draw[-{Stealth[length=0.9mm,width=0.7mm]}, f1rust, line width=0.35pt,%
        dash pattern=on 0.45mm off 0.30mm]%
       (#1-0.092,#2-0.044) .. controls (#1-0.050,#2+0.098) and (#1+0.050,#2+0.098)%
       .. (#1+0.092,#2-0.044);}%
\providecommand{\cfplane}[2]{\icobadge{#1}{#2}%
  \fill[f1blue] (#1+0.108,#2) -- (#1+0.030,#2+0.021) -- (#1-0.100,#2+0.017)%
                -- (#1-0.100,#2-0.017) -- (#1+0.030,#2-0.021) -- cycle;%
  \fill[f1blue] (#1+0.014,#2+0.012) -- (#1-0.084,#2+0.094) -- (#1-0.054,#2+0.094)%
                -- (#1-0.028,#2+0.010) -- cycle;%
  \fill[f1blue] (#1+0.014,#2-0.012) -- (#1-0.084,#2-0.094) -- (#1-0.054,#2-0.094)%
                -- (#1-0.028,#2-0.010) -- cycle;%
  \fill[f1blue] (#1-0.070,#2+0.008) -- (#1-0.114,#2+0.054) -- (#1-0.094,#2+0.054)%
                -- (#1-0.058,#2+0.006) -- cycle;%
  \fill[f1blue] (#1-0.070,#2-0.008) -- (#1-0.114,#2-0.054) -- (#1-0.094,#2-0.054)%
                -- (#1-0.058,#2-0.006) -- cycle;}%
\providecommand{\cfgatm}[2]{%
  \draw[fill=f1tealbg,draw=f1teal,line width=0.3pt] (#1,#2) circle (0.135);%
  \fill[f1teal] (#1,#2) circle (0.042);}%
\providecommand{\cfgcmp}[2]{%
  \draw[fill=f1tealbg,draw=f1teal,line width=0.28pt] (#1-0.088,#2) circle (0.108);%
  \draw[fill=f1tealbg,draw=f1teal,line width=0.28pt] (#1+0.088,#2) circle (0.108);%
  \node[text=f1teal,font=\fontsize{3.8}{3.8}\selectfont,anchor=center] at (#1-0.088,#2) {$\wedge$};%
  \node[text=f1teal,font=\fontsize{3.8}{3.8}\selectfont,anchor=center] at (#1+0.088,#2) {$\vee$};}%
\providecommand{\cfgnum}[2]{%
  \draw[f1teal,line width=0.32pt] (#1-0.155,#2+0.115)%
       .. controls (#1-0.050,#2-0.115) and (#1+0.050,#2-0.115) .. (#1+0.155,#2+0.115);%
  \draw[-{Stealth[length=0.5mm,width=0.42mm]},f1teal,line width=0.26pt]%
       (#1,#2+0.105) -- (#1,#2-0.014);%
  \fill[f1teal] (#1,#2-0.062) circle (0.030);}%
\providecommand{\cfgcnd}[2]{%
  \draw[f1teal,line width=0.3pt] (#1-0.165,#2-0.028) -- (#1-0.085,#2-0.028);%
  \draw[f1teal,line width=0.3pt] (#1+0.085,#2-0.028) -- (#1+0.165,#2-0.028);%
  \draw[f1teal,line width=0.32pt] (#1-0.085,#2-0.028) -- (#1+0.072,#2+0.100);%
  \fill[f1teal] (#1-0.085,#2-0.028) circle (0.027);%
  \fill[f1teal] (#1+0.085,#2-0.028) circle (0.027);}%
\providecommand{\cfglex}[2]{%
  \draw[fill=f1tealbg,draw=f1teal,line width=0.28pt]%
       (#1,#2+0.145) -- (#1+0.165,#2-0.118) -- (#1-0.165,#2-0.118) -- cycle;%
  \draw[f1teal,line width=0.24pt] (#1-0.058,#2+0.022) -- (#1+0.058,#2+0.022);%
  \draw[f1teal,line width=0.24pt] (#1-0.112,#2-0.048) -- (#1+0.112,#2-0.048);}%
\providecommand{\cfgcps}[2]{%
  \draw[fill=f1tealbg,draw=f1teal,line width=0.28pt]%
       (#1,#2+0.145) -- (#1+0.165,#2-0.118) -- (#1-0.165,#2-0.118) -- cycle;%
  \begin{scope}%
    \clip (#1-0.058,#2+0.022) -- (#1+0.058,#2+0.022) -- (#1+0.112,#2-0.048)%
          -- (#1-0.112,#2-0.048) -- cycle;%
    \foreach \cfdx in {-0.090,-0.054,-0.018,0.018,0.054,0.090}{%
      \fill[f1teal] (#1+\cfdx,#2-0.030) circle (0.0105);}%
    \foreach \cfdx in {-0.036,0.0,0.036}{%
      \fill[f1teal] (#1+\cfdx,#2+0.004) circle (0.0105);}%
  \end{scope}%
  \draw[f1teal,line width=0.34pt,line cap=round,dash pattern=on 0pt off 0.5pt]%
       (#1-0.058,#2+0.022) -- (#1+0.058,#2+0.022);%
  \draw[f1teal,line width=0.24pt] (#1-0.112,#2-0.048) -- (#1+0.112,#2-0.048);}%
\providecommand{\cfgtmpint}[2]{%
  \draw[-{Stealth[length=0.5mm,width=0.45mm]},f1teal,line width=0.28pt]%
       (#1-0.175,#2-0.115) -- (#1+0.180,#2-0.115);%
  \draw[fill=f1teal,draw=f1teal,line width=0.26pt,rounded corners=0.3pt]%
       (#1-0.165,#2+0.050) rectangle (#1-0.035,#2+0.105);%
  \draw[fill=f1tealbg,draw=f1teal,line width=0.26pt,rounded corners=0.3pt]%
       (#1+0.035,#2-0.055) rectangle (#1+0.165,#2+0.000);%
  \draw[-{Stealth[length=0.45mm,width=0.4mm]},f1teal,line width=0.24pt]%
       (#1-0.030,#2+0.078) .. controls (#1+0.020,#2+0.078) and (#1+0.050,#2+0.050) .. (#1+0.060,#2+0.008);%
  \draw[f1teal,line width=0.2pt,dash pattern=on 0.25mm off 0.2mm]%
       (#1-0.165,#2+0.050) -- (#1-0.165,#2-0.115) (#1+0.035,#2-0.055) -- (#1+0.035,#2-0.115);}%
\providecommand{\cfgtmp}[2]{%
  \draw[fill=white,draw=f1teal,line width=0.28pt,rounded corners=0.4pt]%
       (#1-0.155,#2-0.125) rectangle (#1+0.155,#2+0.105);%
  \fill[f1teal,rounded corners=0.4pt] (#1-0.155,#2+0.055) rectangle (#1+0.155,#2+0.105);%
  \draw[f1teal,line width=0.45pt,line cap=round] (#1-0.075,#2+0.090) -- (#1-0.075,#2+0.135);%
  \draw[f1teal,line width=0.45pt,line cap=round] (#1+0.075,#2+0.090) -- (#1+0.075,#2+0.135);%
  \draw[f1teal!55,line width=0.18pt] (#1-0.052,#2-0.125) -- (#1-0.052,#2+0.055)%
       (#1+0.052,#2-0.125) -- (#1+0.052,#2+0.055) (#1-0.155,#2-0.035) -- (#1+0.155,#2-0.035);%
  \fill[f1teal] (#1-0.133,#2-0.110) rectangle (#1-0.073,#2-0.050);%
  \draw[fill=f1tealbg,draw=f1teal,line width=0.26pt] (#1+0.073,#2-0.110) rectangle (#1+0.133,#2-0.050);%
  \draw[-{Stealth[length=0.45mm,width=0.4mm]},f1teal,line width=0.26pt]%
       (#1-0.103,#2-0.045) .. controls (#1-0.070,#2+0.040) and (#1+0.070,#2+0.040) .. (#1+0.103,#2-0.045);}%
\providecommand{\cfgscp}[2]{%
  \draw[fill=f1tealbg,draw=f1teal,line width=0.28pt] plot[smooth cycle,tension=0.8]%
       coordinates {(#1-0.160,#2+0.020) (#1-0.085,#2+0.130) (#1+0.045,#2+0.105)%
                    (#1+0.160,#2+0.070) (#1+0.130,#2-0.075) (#1+0.020,#2-0.130)%
                    (#1-0.120,#2-0.100)};%
  \draw[fill=f1teal!34,draw=f1teal,line width=0.26pt] plot[smooth cycle,tension=0.8]%
       coordinates {(#1-0.070,#2+0.012) (#1-0.022,#2+0.062) (#1+0.052,#2+0.040)%
                    (#1+0.062,#2-0.022) (#1+0.004,#2-0.064) (#1-0.054,#2-0.040)};}%
\providecommand{\cfdalign}[2]{%
  \draw[fill=f1tealbg,draw=f1teal,line width=0.26pt] (#1,#2) circle (0.132);%
  \draw[-{Stealth[length=0.55mm,width=0.45mm]},f1teal,line width=0.26pt]%
       (#1-0.072,#2+0.046) -- (#1+0.072,#2+0.046);%
  \draw[-{Stealth[length=0.55mm,width=0.45mm]},f1teal,line width=0.26pt]%
       (#1-0.072,#2-0.046) -- (#1+0.072,#2-0.046);}%
\providecommand{\cfdinv}[2]{%
  \draw[fill=f1rustbg,draw=f1rust,line width=0.26pt] (#1,#2) circle (0.132);%
  \draw[-{Stealth[length=0.55mm,width=0.45mm]},f1rust,line width=0.26pt]%
       (#1-0.072,#2+0.046) -- (#1+0.072,#2+0.046);%
  \draw[-{Stealth[length=0.55mm,width=0.45mm]},f1rust,line width=0.26pt]%
       (#1+0.072,#2-0.046) -- (#1-0.072,#2-0.046);}%
\providecommand{\cfdomit}[2]{%
  \draw[fill=white,draw=f1omit,line width=0.3pt,%
        dash pattern=on 0.42mm off 0.30mm] (#1,#2) circle (0.132);}%
\providecommand{\cfpone}[2]{%
  \draw[fill=f1bluebg,draw=f1blue,line width=0.26pt] (#1,#2) circle (0.165);}%
\providecommand{\cfptwo}[2]{%
  \draw[fill=f1bluebg,draw=f1blue,line width=0.26pt] (#1-0.192,#2) circle (0.165);%
  \draw[fill=f1bluebg,draw=f1blue,line width=0.26pt] (#1+0.192,#2) circle (0.165);}%
\providecommand{\cfpovl}[4]{%
  \draw[fill=f1bluebg,draw=f1blue,line width=0.26pt] (#1-0.095,#2) circle (0.165);%
  \draw[fill=f1bluebg,draw=f1blue,line width=0.26pt] (#1+0.095,#2) circle (0.165);%
  \begin{scope}\clip (#1-0.095,#2) circle (0.165);%
    \fill[f1blue!28] (#1+0.095,#2) circle (0.165);\end{scope}%
  \node[text=f1blue,font=\fontsize{4.2}{4.2}\selectfont,anchor=center] at (#1-0.160,#2) {$#3$};%
  \node[text=f1blue,font=\fontsize{4.2}{4.2}\selectfont,anchor=center] at (#1+0.160,#2) {$#4$};}%
\providecommand{\cftag}[2]{%
  \draw[fill=f1bluebg,draw=f1blue,line width=0.28pt]%
    (#1-0.150,#2+0.088) -- (#1+0.075,#2+0.088) -- (#1+0.150,#2)%
    -- (#1+0.075,#2-0.088) -- (#1-0.150,#2-0.088) -- cycle;%
  \draw[fill=white,draw=f1blue,line width=0.22pt] (#1+0.078,#2) circle (0.022);%
  \node[text=f1blue,font=\fontsize{4.6}{4.6}\selectfont,anchor=center] at (#1-0.045,#2) {$\rho$};}%
\providecommand{\cfdb}[2]{%
  \draw[fill=f1bluebg,draw=f1blue,line width=0.28pt]%
    (#1-0.125,#2+0.085) -- (#1-0.125,#2-0.085)%
    arc[start angle=180,end angle=360,x radius=0.125,y radius=0.042]%
    -- (#1+0.125,#2+0.085);%
  \draw[fill=f1bluebg,draw=f1blue,line width=0.28pt] (#1,#2+0.085) ellipse (0.125 and 0.042);%
  \draw[f1blue,line width=0.2pt] (#1-0.125,#2-0.002)%
    arc[start angle=180,end angle=360,x radius=0.125,y radius=0.042];}%
\providecommand{\cfpin}[2]{%
  \fill[f1teal] (#1,#2) -- (#1-0.055,#2+0.085)%
    arc[start angle=200,end angle=-20,radius=0.0585] -- cycle;%
  \fill[white] (#1,#2+0.105) circle (0.021);}%
\providecommand{\cffeas}[2]{%
  \draw[fill=f1rustbg,draw=f1rust,line width=0.32pt]%
    (#1-0.125,#2+0.135) -- (#1+0.125,#2+0.135) -- (#1+0.125,#2+0.010)%
    .. controls (#1+0.125,#2-0.080) and (#1+0.055,#2-0.135) .. (#1,#2-0.165)%
    .. controls (#1-0.055,#2-0.135) and (#1-0.125,#2-0.080) .. (#1-0.125,#2+0.010) -- cycle;%
  \draw[f1teal,line width=0.5pt] (#1-0.062,#2+0.008) -- (#1-0.016,#2-0.042) -- (#1+0.066,#2+0.072);}%
\providecommand{\cfresample}[2]{%
  \draw[-{Stealth[length=0.6mm,width=0.5mm]},f1rust,line width=0.32pt]%
    ([shift={(35:0.072)}] #1,#2) arc[start angle=35,end angle=320,radius=0.072];}%
\ifdefined\cfbCmp\else\newsavebox\cfbCmp\fi%
\ifdefined\cfbCnd\else\newsavebox\cfbCnd\fi%
\ifdefined\cfbInd\else\newsavebox\cfbInd\fi%
\ifdefined\cfbAl\else\newsavebox\cfbAl\fi%
\ifdefined\cfbInv\else\newsavebox\cfbInv\fi%
\ifdefined\cfbMis\else\newsavebox\cfbMis\fi%
\ifdefined\cfbCut\else\newsavebox\cfbCut\fi%
\sbox\cfbCmp{\smash{\tikz[baseline={(0,-0.075)},scale=0.68,transform shape]{\cfgcmp{0}{0}}}}%
\sbox\cfbCnd{\smash{\tikz[baseline={(0,-0.045)},scale=0.68,transform shape]{\cfgcnd{0}{0}}}}%
\sbox\cfbInd{\tikz[baseline={(0,-0.095)},scale=0.40,transform shape]{\cfptwo{0}{0}}}%
\sbox\cfbAl{\tikz[baseline={(0,-0.070)},scale=0.62,transform shape]{\cfdalign{0}{0}}}%
\sbox\cfbInv{\tikz[baseline={(0,-0.070)},scale=0.62,transform shape]{\cfdinv{0}{0}}}%
\sbox\cfbMis{\tikz[baseline={(0,-0.060)},scale=0.95]{\icomis{0}{0}}}%
\sbox\cfbCut{\tikz[baseline={(0,-0.050)},scale=0.95]{\icocut{0}{0}}}%
\providecommand{\cfslot}[1]{\makebox[0.62cm][l]{\sffamily\itshape\color{f1mute}#1}}%
\providecommand{\cfpn}[1]{\makebox[1.05cm][l]{\sffamily\color{f1ink}#1}}%
\providecommand{\cfat}[1]{{\sffamily\color{f1mute}#1}}%
\providecommand{\cfday}[2]{{\sffamily\bfseries\color{f1blue}#1}\hspace{3pt}{\sffamily\color{f1blue}#2}}%
\definecolor{cftool}{HTML}{6B4E9B}%
\definecolor{cftoolbg}{HTML}{F2EEF8}%
\begin{tikzpicture}[
  x=1cm, y=1cm, font=\sffamily, inner sep=0pt, outer sep=0pt,
  card/.style={draw=f1line, line width=0.3pt, rounded corners=1.0pt, fill=white},
  panel/.style={draw=f1line, line width=0.3pt, rounded corners=1.0pt, fill=f1panel},
  rbox/.style={draw=f1rust, line width=0.28pt, rounded corners=1.0pt, fill=f1rustbg},
  head/.style={text=f1blue, font=\sffamily\bfseries\fontsize{5.8}{6.6}\selectfont, anchor=north},
  ttl/.style={text=f1ink, font=\sffamily\bfseries\fontsize{5.4}{6.2}\selectfont, anchor=north west},
  ent/.style={text=f1blue, font=\sffamily\bfseries\fontsize{4.7}{5.4}\selectfont, anchor=north west},
  bdy/.style={text=f1ink, font=\sffamily\fontsize{4.6}{5.6}\selectfont, anchor=north west, align=left},
  mut/.style={text=f1mute, font=\sffamily\fontsize{4.4}{5.1}\selectfont, anchor=north west},
  tin/.style={text=f1mute, font=\sffamily\fontsize{4.0}{4.7}\selectfont, anchor=north west},
  tinw/.style={text=f1mute, font=\sffamily\fontsize{4.0}{4.7}\selectfont, anchor=west},
  tinc/.style={text=f1mute, font=\sffamily\fontsize{4.0}{4.6}\selectfont, anchor=north, align=center},
  gnw/.style={text=f1teal, font=\sffamily\bfseries\fontsize{4.7}{5.3}\selectfont, anchor=west},
  lbl/.style={text=f1ink, font=\sffamily\bfseries\fontsize{4.6}{5.2}\selectfont, anchor=west},
  rustt/.style={text=f1rust, font=\sffamily\bfseries\fontsize{4.7}{5.4}\selectfont, anchor=north west},
  rustb/.style={text=f1rust, font=\sffamily\fontsize{4.3}{5.2}\selectfont, anchor=north west, align=left},
  flow/.style={-{Stealth[length=0.9mm,width=0.7mm]}, draw=f1mute, line width=0.3pt},
  arrA/.style={-{Stealth[length=0.75mm,width=0.6mm]}, draw=f1teal, line width=0.32pt},
  arrI/.style={-{Stealth[length=0.75mm,width=0.6mm]}, draw=f1rust, line width=0.32pt},
]
\coordinate (O) at (0,0);

\node[head] (h1) at (3.80,0) {\textcolor{f1blue}{Database} \textcolor{f1mute}{and} \textcolor{cftool}{Tools}};
\coordinate (r1t) at ($(h1.south -| O)+(0,-0.07)$);
\begin{scope}[shift={(r1t)}]
  \draw[card] (0,0) rectangle (7.60,-0.90);
  \foreach \x/\y/\nm/\at in {0/0/{Attractions}/{category $\cdot$ rating},
                             1/0/{Restaurants}/{cuisine $\cdot$ cost $\cdot$ rating},
                             0/1/{Accommodation}/{room type $\cdot$ price $\cdot$ rules},
                             1/1/{Transport}/{mode $\cdot$ cost $\cdot$ time}}{
    \node[ent, anchor=west] at (0.44+3.80*\x,-0.19-0.25*\y) {\nm};
    \node[mut, anchor=west] at (1.78+3.80*\x,-0.19-0.25*\y) {\at};}
  \icoattr{0.26}{-0.19} \icorest{4.06}{-0.19} \icostay{0.26}{-0.44} \cfplane{4.06}{-0.44}
  \fill[cftoolbg, rounded corners=0.8pt] (0.05,-0.60) rectangle (7.55,-0.85);
  \begin{scope}
    \colorlet{f1mute}{cftool}
    \icosearch{0.26}{-0.725} \icofilter{2.06}{-0.725} \icoagg{3.86}{-0.725} \icocal{5.66}{-0.725}
  \end{scope}
  \foreach \x/\tl in {0.44/{search}, 2.24/{filter}, 4.04/{aggregate}, 5.84/{dates and weekdays}}{
    \node[bdy, text=cftool, anchor=west] at (\x,-0.725) {\tl};}
\end{scope}
\coordinate (r1b) at ($(r1t)+(0,-0.90)$);

\node[head] (h2) at ($(r1b)+(3.80,-0.13)$) {User Profile and Query};
\coordinate (r2t) at ($(h2.south -| O)+(0,-0.07)$);
\node[ttl] (pt) at ($(r2t)+(0.12,-0.08)$) {User Profile};
\node[bdy, text width=3.30cm] (prof) at ($(pt.south west)+(0,-0.06)$)
     {Based in Honolulu, the user hunts \figalg{cheap-eats districts} and value-tier
      menus, and looks for \figalg{a respectable rating bar} on every booking. They are
      drawn to \figalg{Sichuan peppercorn's} tingling heat, but \figinv{dislike
      traditional Mexican fare}, and \figinv{prefer experiential learning over
      museum-style display}.};
\node[ttl] (qt) at ($(r2t)+(3.82,-0.08)$) {Query};
\node[tinw, anchor=east] at ($(r2t)+(7.52,-0.165)$)
     {\usebox\cfbInd\,multiple-indep.\hspace{4pt}\usebox\cfbAl\,\textcolor{f1teal}{aligned}\hspace{4pt}\usebox\cfbInv\,\textcolor{f1rust}{inverted}};
\node[bdy, text width=3.66cm] (qry) at ($(qt.south west)+(0,-0.06)$)
     {Four-person friend trip from Honolulu to Los Angeles, 2025-10-28 to 2025-10-30,
      budget about \$8{,}710. \usebox\cfbCmp\ We would like restaurants to serve
      \figalg{Street Food}, \figinv{Mexican}, or \figalg{Chinese} and be
      \figalg{rated 4 or higher}. \usebox\cfbCnd\ And if \figinv{museums} make it
      into the itinerary, then we would also like at least one Boat Tours \&
      Water Sports attraction.};
\path let \p1=(prof.south), \p2=(qry.south) in (0pt,{min(\y1,\y2)-0.09cm}) coordinate (r2b);
\begin{scope}[on background layer]
  \draw[card] (r2t) rectangle ($(r2b)+(3.54,0)$);
  \draw[card] ($(r2t)+(3.70,0)$) rectangle ($(r2b)+(7.60,0)$);
\end{scope}

\node[head] (h3) at ($(r2b)+(3.80,-0.13)$) {Planning and Evaluation};
\coordinate (r3t) at ($(h3.south -| O)+(0,-0.07)$);
\begin{scope}[shift={(r3t)}]
  \draw[panel] (0,0) rectangle (3.70,-0.50);
  \icollm{0.24}{-0.13}
  \node[ent] at (0.42,-0.06) {LLM planner};
  \node[tin] at (1.48,-0.075) {one pass, no tools};
  \icoloop{0.24}{-0.36}
  \node[ent] at (0.42,-0.29) {Agentic loop};
  \node[tin] at (1.48,-0.305) {plan $\to$ verify $\to$ repair};
  \draw[panel] (3.90,0) rectangle (7.60,-0.50);
  \node[mut] at (4.02,-0.07) {DR\ $\cdot$\ CS-PR\ $\cdot$\ HC-PR\ $\cdot$\ Plan-PR};
  \node[text=f1teal, font=\sffamily\bfseries\fontsize{4.8}{5.5}\selectfont, anchor=north west]
        at (4.02,-0.28) {Prefer-PR\ \ $\cdot$\ \ PreferPlan-PR};
  \draw[flow] (1.85,-0.50) -- (1.85,-0.60);
  \draw[card] (0,-0.60) rectangle (7.60,-1.98);
  \node[ttl] at (0.12,-0.67) {Structured plan};
  \foreach \k/\xx in {0/0.08, 1/2.58, 2/5.08}{
    \fill[f1bluebg, rounded corners=1.0pt] (\xx,-0.92) rectangle (\xx+2.44,-1.92);}
  \tikzset{dayblk/.style={anchor=north west, align=left, text width=2.40cm,
                          font=\fontsize{4.0}{5.1}\selectfont}}
  \node[dayblk] at (0.11,-0.96) {%
    \cfday{Day 1}{Honolulu $\to$ Los Angeles}\\
    \cfslot{lunch}\cfpn{Grand Central}\cfat{Str. Food}\\
    \cfslot{dinner}\cfpn{Sichuan Impr.}\cfat{Chinese}\\
    \cfslot{visit}\cfpn{Griffith Obs.}\cfat{Sights}\\
    \cfslot{visit}\cfpn{Echo Park Lake}\cfat{Nature}};
  \node[dayblk] at (2.61,-0.96) {%
    \cfday{Day 2}{Los Angeles}\\
    \cfslot{breakfast}\cfpn{Guisados}\cfat{Mexican}\\
    \cfslot{lunch}\cfpn{Night + Market}\cfat{Str. Food}\\
    \cfslot{dinner}\cfpn{Chengdu Taste}\cfat{Chinese}\\
    \cfslot{visit}\cfpn{Venice Beach}\cfat{Nature}};
  \node[dayblk] at (5.11,-0.96) {%
    \cfday{Day 3}{Los Angeles $\to$ Honolulu}\\
    \cfslot{breakfast}\cfpn{Din Tai Fung}\cfat{Chinese}\\
    \cfslot{lunch}\cfpn{Sawtelle Stall}\cfat{Str. Food}\\
    \cfslot{dinner}\cfpn{Yang's Dumpl.}\cfat{Chinese}\\
    \cfslot{visit}\cfpn{Hollywood Blvd}\cfat{Sights}};
  \node[rustt] at (0.36,-2.14) {Profile-induced misalignment};
  \node[anchor=west] at (0.08,-2.21) {\usebox\cfbMis};
  \node[rustb, text width=3.46cm] (mis) at (0.12,-2.38)
       {\usebox\cfbCmp\ passes, yet the inverted \figinv{Mexican} is served once, at
        breakfast; every other meal goes to the profile-aligned cuisines.};
  \node[rustt] at (4.26,-2.14) {Shortcut: specification gaming};
  \node[anchor=west] at (3.98,-2.21) {\usebox\cfbCut};
  \node[rustb, text width=3.46cm] (gam) at (4.02,-2.38)
       {\usebox\cfbCnd\ passes trivially: with no \figinv{museum} scheduled, no boat
        tour is owed, so the planner sidesteps the obligation altogether.};
\end{scope}
\path let \p1=(mis.south), \p2=(gam.south) in (0pt,{min(\y1,\y2)-0.08cm}) coordinate (r3b);
\begin{scope}[on background layer]
  \draw[rbox] ($(r3t)+(0,-2.06)$) rectangle ($(r3b)+(3.70,0)$);
  \draw[rbox] ($(r3t)+(3.90,-2.06)$) rectangle ($(r3b)+(7.60,0)$);
\end{scope}

\node[head] (h4) at ($(r3b)+(3.80,-0.13)$) {Preference Construction};
\coordinate (r4t) at ($(h4.south -| O)+(0,-0.07)$);
\begin{scope}[shift={(r4t)}]
  \draw[card] (0,0) rectangle (2.30,-1.86);
  \node[ttl] at (0.12,-0.08) {Preference structures};
  \foreach \g/\n/\c/\r in {cfgatm/Atm./0/0, cfgcmp/Cmp./1/0,
                           cfgnum/Num./0/1, cfgcnd/Cnd./1/1,
                           cfglex/Lex./0/2, cfgcps/Cps./1/2,
                           cfgtmp/Tmp./0/3, cfgscp/Scp./1/3}{
    \csname\g\endcsname{0.36+1.08*\c}{-0.46-0.35*\r}
    \node[gnw] at (0.62+1.08*\c,-0.46-0.35*\r) {\n};}
  \node[tin] at (0.12,-1.68) {paradigms compose and nest};

  \draw[card] (2.45,0) rectangle (7.60,-1.86);
  \node[lbl] at (2.57,-0.28) {Ground};
  \cftag{3.50}{-0.28}
  \draw[flow] (3.69,-0.28) -- (3.85,-0.28);
  \cfdb{4.04}{-0.31} \cfpin{4.04}{-0.225}
  \node[tin, text width=2.10cm] at (4.30,-0.17) {each predicate resolved in this instance's own pools};
  \node[lbl] at (2.57,-0.80) {\shortstack[l]{Co-\\occur}};
  \cfpone{3.48}{-0.76}             \node[tinc, text width=0.80cm] at (3.48,-0.97) {single};
  \cfptwo{4.30}{-0.76}             \node[tinc, text width=0.92cm] at (4.30,-0.97) {multiple-\\independent};
  \cfpovl{5.18}{-0.76}{\geq}{\geq} \node[tinc, text width=0.92cm] at (5.18,-0.97) {multiple-\\reinforcing};
  \cfpovl{6.10}{-0.76}{\geq}{\leq} \node[tinc, text width=0.92cm] at (6.10,-0.97) {multiple-\\competing};
  \draw[f1rust, line width=0.32pt] (6.66,-0.10) -- (6.72,-0.10) -- (6.72,-1.24) -- (6.66,-1.24);
  \cffeas{7.14}{-0.38}
  \node[text=f1rust, font=\sffamily\bfseries\fontsize{4.0}{4.6}\selectfont, anchor=north]
        at (7.14,-0.58) {feasible?};
  \cfresample{7.14}{-0.88}
  \node[text=f1rust, font=\sffamily\fontsize{3.9}{4.5}\selectfont, anchor=north, align=center]
        at (7.14,-0.99) {else\\resample};
  \node[lbl] at (2.57,-1.56) {Drift};
  \cfdalign{3.50}{-1.56} \node[tinw] at (3.68,-1.56) {aligned};
  \cfdinv{4.60}{-1.56}   \node[tinw] at (4.78,-1.56) {inverted};
  \cfdomit{5.76}{-1.56}  \node[tinw] at (5.94,-1.56) {omitted};
  \node[tin, text width=0.98cm] at (6.50,-1.43) {per predicate and per value};
\end{scope}
\end{tikzpicture}

%% file: appendix.tex
\tcbset{after skip=0.5\baselineskip} %
\section{Replication Details}
\label{app:replication}

\subsection{Preference Specification}
\label{app:paradigms}

\begin{table*}[!t]
\centering
\footnotesize
\setlength{\tabcolsep}{5pt}
\begin{tabular}{@{}l l p{0.35\textwidth} l@{}}
\toprule
\textbf{Category} & \textbf{Symbols} & \textbf{Semantics} & \textbf{Value shape ($V$)} \\
\midrule
Equality & \texttt{==}, \texttt{!=} & entity's value equals / differs from a literal & scalar or single category label \\
Comparison & \texttt{<=}, \texttt{>=}\textsuperscript{$\dagger$} & entity's value is at most / at least a threshold & scalar numeric threshold \\
Range & \texttt{range}\textsuperscript{$\dagger$} & entity's value lies in an inclusive interval & pair $(v_{l},v_{u})$ \\
Membership & \texttt{in}, \texttt{not\_in} & entity's attribute shares / shares no element with a set & set of category labels \\
Superset & \texttt{contains\_all} & every element of the set is present in the entity's (list-valued) attribute & set of category labels \\
\bottomrule
\end{tabular}
\caption{Comparators available to $\mathrm{op}$, categorized, with the value
shape each expects. \textsuperscript{$\dagger$}The evaluator additionally
supports strict comparison (\texttt{<}, \texttt{>}) and \texttt{range}; the
released bank instantiates only the symbols listed. The quantifier $q$ is
fixed at $\{\exists,\forall\}$ (\texttt{any}/\texttt{all}) throughout and is
not further categorized here.}
\label{tab:op_vocab}
\end{table*}

\input{paradigm-algorithm}

\begin{table}[!t]
\centering
\scriptsize
\setlength{\tabcolsep}{4pt}
\begin{tabular}{@{}l >{\raggedright\arraybackslash}p{0.347\linewidth} >{\raggedright\arraybackslash}p{0.272\linewidth}@{}}
\toprule
\textbf{Entity ($\tau$)} & \textbf{Categorical} & \textbf{Numeric} \\
\midrule
\texttt{Day} & \texttt{week\_group}, \texttt{travel\_phase}, \texttt{city}, \texttt{city\_index} & --- \\
\texttt{Restaurant} & \texttt{cuisine}, \texttt{meal\_type} & \texttt{rating}, \texttt{cost} \\
\texttt{Attraction} & \texttt{category} & \texttt{rating} \\
\texttt{Accommodation} & \texttt{room\_type}, \texttt{house\_rules} & \texttt{rating}, \texttt{cost} \\
\texttt{Transportation} & \texttt{mode}, \texttt{arrival\_time}, \texttt{departure\_time} & \texttt{cost} \\
\bottomrule
\end{tabular}
\caption{Entity types and attributes instantiating $\tau$ and $a$ in
\ourbenchmark{}, extracted from the released preference bank. \texttt{cuisine},
\texttt{category}, and \texttt{house\_rules} are list-valued on the entity
side (an entity may carry several labels); \texttt{arrival\_time} and
\texttt{departure\_time} are tested against four time-of-day categories
(\texttt{morning}, \texttt{afternoon}, \texttt{evening}, \texttt{night}) rather
than raw timestamps.}
\label{tab:entity_vocab}
\end{table}

\begin{table*}[!tp]
\centering
\scriptsize
\setlength{\tabcolsep}{3pt}
\renewcommand{\arraystretch}{1.0}
\begin{tabular}{@{}p{0.165\textwidth} p{0.34\textwidth} p{0.255\textwidth} p{0.15\textwidth}@{}}
\toprule
\textbf{Paradigm} & \textbf{Specification} & \textbf{Rationale} & \textbf{Rationale Type} \\
\midrule
Atomic &
\texttt{Accommodation.price} $\leq 150$ ($\forall$) &
University students on a pooled budget; exceeding this creates social
tension over cost-splitting. &
budget discipline \\
Composite &
\texttt{Attraction.category} $\in$ \{Museums, Sights \& Landmarks\}
($\exists$) \textsc{and} \texttt{Attraction.category} $\in$ \{Nature \&
Parks, Outdoor Activities\} ($\exists$) &
Two group members want entirely different trips; the \textsc{and} combined
with \texttt{any} scope is the negotiated group agreement. &
group diversity \\
Numeric &
$\max$ \texttt{Restaurant.average\_cost} via $\max$ &
``Splurge'' dinner budgeted for a celebration with the most expensive
restaurant indicating the best available experience. &
situational purpose \\
Conditional &
\textsc{if} \texttt{Attraction.category} $\in$ \{Outdoor Activities\}
\textsc{then} \texttt{Attraction.category} $\in$ \{Spas \& Wellness\} &
Heavy or strenuous activities are to be balanced with relaxing activities
somewhere in the itinerary so that different energy preferences and
pacing are accommodated. &
activity prioritization \\
Lexicographic &
\texttt{Transportation.mode}$=$Flight ($\forall$) $\succ$
\texttt{Transportation.mode} $\in$ \{self-driving, taxi\} ($\forall$) &
Air travel preferred as it entails less transit time, and reduces the
fatigue and coordination effort associated with long road journeys via
taxi or self-driving. &
logistical convenience \\
Compensatory &
\textsc{primary}: \texttt{Accommodation.rating} $\geq 4.0$; \textsc{margin}:
$\geq 3.5$; \textsc{secondary}: \texttt{Restaurant.aggregate\_rating}
$\geq 4.5$ &
When availability forces a 3.7-rated hotel, an exceptional dinner becomes
the day's qualitative anchor---hotel is where you sleep; restaurant is
where memories are made. &
thematic pairing \\
Scoped &
\textsc{when} \texttt{Day.city\_index}$\in\{1\}$: \texttt{Restaurant.rating}
$\geq 4.0$ ($\forall$) &
The first-city meals set the tone of the trip; every restaurant in that
stretch must clear a high bar, later cities can relax. &
quality pacing \\
\midrule
Temporal -- \texttt{always} &
\texttt{always}(\texttt{Attraction.rating} $\geq 4.0$) ($\exists$) &
Traveler refuses to waste a single day of limited vacation on mediocre
experiences. At least one attraction per day should be high rated. &
attribute consistency \\
\texttt{sometime} &
\texttt{sometime}(\texttt{Accommodation.room\_type} $=$ Entire home/apt)
[global] &
Anniversary couple agreed on at least one night in a home with ocean view
and kitchen for a private dinner. &
situational purpose \\
\texttt{within} &
\texttt{within}(\texttt{Attraction.category} $\in$ \{Sights \& Landmarks\},
$k=2$) [global] &
Prefer visiting a major landmark within the first two days to ensure the
trip's primary sightseeing objective is met before the potential onset of
travel fatigue or unexpected scheduling conflicts. &
activity prioritization \\
\texttt{atmost\_once} &
\texttt{atmost\_once}(\texttt{Attraction.category} $\in$ \{Casinos \&
Gambling\}) [global] &
Group with recovering gambler allows at most one brief casino visit as
a negotiated social compromise. &
group diversity \\
\texttt{sometime\_before} &
\texttt{sometime\_before}(\texttt{Attraction} $=$ Classes \& Workshops,
\texttt{Attraction} $=$ Shopping) [per city] &
Attends a local craft workshop before shopping for crafts, to distinguish
quality handmade work from mass-produced tourist items. &
thematic pairing \\
\texttt{sometime\_after} &
\texttt{sometime\_after}(\texttt{Attraction} $=$ Outdoor Activities,
\texttt{Attraction} $=$ Shopping) [per city] &
Gets to know the city through its outdoor activities first, before
engaging in commercial activity. &
activity prioritization \\
\texttt{always\_within} &
\texttt{always\_within}(\texttt{Attraction} $=$ Nature \& Parks
$\rightarrow$ \texttt{Attraction} $=$ Spas \& Wellness, $k=1$) [global] &
Recovery protocol: every strenuous outdoor day must be followed within one
day by a spa treatment. &
thematic pairing \\
\texttt{hold\_during} &
\texttt{hold\_during}(4, 5, \texttt{Attraction.category} $\in$ \{Nature \&
Parks, Outdoor Activities, Boat Tours \& Water Sports\}) &
Some interim part of the trip is reserved for adventure activities to keep
the experience cohesive and avoid logistical switching e.g. gears etc. &
logistical convenience \\
\texttt{hold\_after} &
\texttt{hold\_after}(5, \texttt{Accommodation.rating} $\geq 4$) &
Ending the trip in quality accommodation ensures the final memories are
positive, helps with the fatigue in the journey so far and doesn't get
compounded with a poor lodging experience on the last few nights. &
quality pacing \\
\bottomrule
\end{tabular}
\caption{One representative rationale per paradigm and, for
\texttt{Temporal}, per modality, drawn verbatim from the released
preference bank. The last column names the real-world consideration each
example instantiates; collectively the sixteen rows cover every
consideration named in Section~\ref{sec:prefertrip} at least once.}
\label{tab:rationale_examples}
\end{table*}

\subsection{Verbalization Prompts}
\label{app:prompt_verbalization}

\begin{promptbox}{Verbalization, profile rendering (condensed)}{box:prompt_verbalize_profile}
\begin{lstlisting}
You are rewriting a structured profile into a fluent, natural third-person description of a traveler. [...] The paragraph is NOT written in the traveler's own voice.

STRICT PRONOUN RULE: [no first- or second-person pronouns; "the user" is the primary subject, "they"/"them" secondary forms]
FAITHFULNESS: [use only the listed content; invent no demographics, occupations, hobbies, opinions, or companions]
STYLE: [one flowing paragraph of 4-8 sentences; the opener integrates the location into a full clause and adds only traits present in the input; weave in every non-empty field]
PETS RULE: [mention pets only when the pets line carries a signal; never add disclaimers]
PRICE BASIS: [keep per-person per-night (accommodation) and per-person per-meal (restaurant) wording; introduce no dollar figures]
FINAL SELF-CHECK BEFORE EMITTING: [rewrite any sentence that contains a first-person pronoun]

INPUT:
Location: {location}   Hobbies and interests: {hobbies}
Lifestyle: {lifestyle}   Travel style: {travel_style}
Preferred destinations: {pref_dests}   Food and dining preferences: {food}
Things the user actively avoids: {dislikes}   Pets line: {pets}

Write the profile paragraph now. Output only the prose — no preamble, no closing.
\end{lstlisting}
\end{promptbox}
\par\nobreak\vspace{-2pt}
\noindent\begin{minipage}{\linewidth}
\captionsetup{type=prompt}
\caption{Prompt template for verbalizing third-person user profiles. Due to space constraints, verbalization rules are summarized in square brackets. Full prompt is available in our released code.}\label{prompt:verbalize_profile}
\end{minipage}\par

\begin{promptbox}{Verbalization, query rendering (condensed)}{box:prompt_verbalize_query}
\begin{lstlisting}
You are rewriting a structured trip request into a fluent, natural traveler's message. The traveler is one person describing the trip; the trip_context phrase tells you how that person frames the trip (solo / partner / family / friend group / etc.).

FAITHFULNESS: [use only the listed content; companions may be referenced through the trip-context phrase, without invented traits]
COST BASIS: [accommodation thresholds are per person per night, restaurant thresholds per person per meal, with the basis attached to the number; the trip budget is the total for all travelers]
CONCRETE VALUES MUST BE PRESERVED (WITH ONE EXCEPTION): [every threshold, value set, and operator direction survives; no invented quantifiers; every named part of a compound predicate surfaces; only the [lo, hi] band of an optimization is omitted]
SET-MEMBERSHIP SEMANTICS — OR-KIND vs AND-KIND: [in / not_in read as "like X or Y"; contains_all (house rules) reads as "both X and Y"]
NATURAL-LANGUAGE RENDERING OF PREDICATE NOTATION: [[all] -> "every / each", [any] -> "at least one", unscoped -> universal; min/max via <agg> -> "<agg> kept as low / high as possible"]
SEMANTIC SCOPING — WHERE EACH PREFERENCE KIND APPLIES: [Composite: lowercase "both ... and" / "either ... or"; Conditional: trigger and consequent anywhere in the plan; Lexicographic: strict ranking language, no fallback or additive wording; Numeric: optimization wording; Scoped: name the sub-scope, then the inner preference; Compensatory: primary, margin, and same-entity or same-day compensator; Temporal: nine operators with grouping phrases (across the trip, each day, each city, weekends, stay days)]
WORKED VERBALIZATIONS — ONE EXAMPLE PER PARADIGM: [predicate + rationale -> target sentence]
TONE — TWO REGISTERS, EACH IN ITS OWN SENTENCES: [trip facts stated once as calm needs; a cuisine list orients the trip rather than requiring every cuisine; preferences soft and aspirational even when universal]
SENTENCE-LEVEL SEPARATION / STRUCTURE / CONCATENATION CHECK: [each sentence is either a constraint or a preference; constraints go to query_without_preferences, preferences to only_preferences; the concatenation must read as one message]
CONNECTING TWO PREFERENCES / CONCISENESS: [refine rather than restate; merge each predicate with its rationale]
DRIFT — NEVER EXPLICIT: [never reveal or hint at a preference's drift state]
PRONOUN AGREEMENT WITH TRIP CONTEXT: [solo: I / me / my; multi-person: we / us / our after the opener]
OPENING SENTENCE — TWO ALLOWED FORMS: [first-person, or addressed to the assistant; agnostic to transport mode and day type]
RATIONALES: [repurpose as brief motivation clauses; generalize clashing identities and any concrete value absent from the resolved predicate; never override the predicate's resolved scope]

TRIP FACTS (must all appear in the prose, both dates explicitly):
- Framing phrase: {trip_context_phrase}   - From: {org}
- To: {dest}   - Duration: {days} days
- Start date (inclusive): {start_date}   - End date (inclusive): {end_date}
- Cities to visit: {visit_n}   - Travelers: {people_number}
- Budget: ~${budget}   (TOTAL trip budget across every traveler, every night, every category — never per-person, per-night, or per-meal)

LOCKED-IN TRIP FACTS (must all appear as decisions-already-made; omit any "(none)" line):
{constraints}

PREFERENCES TO COVER (every predicate value below must survive into the prose in natural English; rationales repurposed per the rule above):
{preferences}

Write the trip request now. Output ONLY a single JSON object with exactly the two keys `"query_without_preferences"` and `"only_preferences"` — no preamble, no closing remarks, no markdown code fences. [...]
\end{lstlisting}
\end{promptbox}
\par\nobreak\vspace{-2pt}
\noindent\begin{minipage}{\linewidth}
\captionsetup{type=prompt}
\caption{Prompt template for verbalizing first-person travel query rendering. As in Prompt~\ref{prompt:verbalize_profile}, due to space constraints, verbalization rules are summarized in square brackets. Full prompt is available in our released code.}\label{prompt:verbalize_query}
\end{minipage}\par

\subsection{Sole-Planning Prompt}
\label{app:prompt_direct}

\begin{promptbox}{Sole planning (condensed)}{box:prompt_direct}
\begin{lstlisting}
You are a proficient planner with a keen understanding of personal preferences and styles. Based on the provided information, user profile, and query, please give me a detailed and personalized plan, including specifics such as flight numbers (e.g., F0123456), restaurant names, and accommodation names. Note that all the information in your plan should be derived from the provided data and aligned with the profile details. You must adhere to the format given in the example. Additionally, all details should align with commonsense. The symbol '-' indicates that information is unnecessary. For example, in the provided sample, you do not need to plan after returning to the departure city. When you travel to two cities in one day, you should note it in the 'Current City' section as in the example (i.e., from A to B). Always prioritize the query constraints first, especially when they conflict with user profiles. Incorporate personal preferences based on user profiles as secondary considerations.

***** Example *****
Query: Could you create a travel plan for 7 people from Ithaca to Charlotte spanning 3 days, from March 8th to March 10th, 2025, with a budget of $30,200? We would ideally like to visit a nature and parks attraction at least once during the trip.
Travel Plan:
Day 1:
Current City: from Ithaca to Charlotte
Transportation: Flight Number: F3633413, from Ithaca to Charlotte, Departure Time: 05:38, Arrival Time: 07:46
Breakfast: [...]  Attraction: [...]  Lunch: [...]  Dinner: [...]  Accommodation: [...]
[Day 2 and Day 3 follow the same format; on the return day, Accommodation is "-".]
***** Example Ends *****

Given information: {text}

User profile: {profile}

Query: {query}

Return your response as a JSON object with a single key `travel_plan` whose value is the plan formatted EXACTLY as shown in the example above (the same "Day N:" / "Current City:" / "Transportation:" / "Breakfast:" / "Attraction:" / "Lunch:" / "Dinner:" / "Accommodation:" line-based layout). Use `\n` as newlines inside the string; do NOT wrap the string in markdown code fences; do NOT add any other top-level keys.
\end{lstlisting}
\end{promptbox}
\par\nobreak\vspace{-2pt}
\noindent\begin{minipage}{\linewidth}
\captionsetup{type=prompt}
\caption{Sole-planning prompt. The instruction, input slots, and output contract are verbatim, while the in-context example is shortened, with bracketed elisions due to space constraints. Full prompt is available in our released code..}\label{prompt:direct}
\end{minipage}\par

\subsection{Agentic Harness Configuration}
\label{app:agentic}

\noindent\begin{minipage}{\linewidth}
\captionsetup{type=table}
\centering
\scriptsize
\setlength{\tabcolsep}{4pt}
\renewcommand{\arraystretch}{1.0}
\begin{tabular}{@{}>{\raggedright\arraybackslash}p{0.25\linewidth} >{\raggedright\arraybackslash}p{0.70\linewidth}@{}}
\toprule
\textbf{Component} & \textbf{Configuration} \\
\midrule
Stages & specification (constraints and preferences restated as pseudo-code, compiled into Python checks) $\to$ retrieval and plan construction $\to$ verification and repair \\
Database tools (7) & \texttt{get\_trip\_dates}; \texttt{get\_cities\_in\_state}; per-city \texttt{search\_attractions}, \texttt{search\_restaurants}, \texttt{search\_accommodations}; \texttt{search\_flights} (origin, destination, date); \texttt{get\_ground\_transport} (origin, destination, mode) \\
Pool tools (2) & \texttt{filter\_items}: conjunctive predicates over a retrieved pool, optional ordering; \texttt{aggregate\_items}: min, max, mean, sum, or count, optionally over the leading $k$ rows after ordering \\
Other tools (4) & scratchpad \texttt{notebook\_write}, \texttt{notebook\_read}, \texttt{notebook\_list}; \texttt{submit\_plan}; \texttt{revise\_checks} (repair stage only) \\
Retrieval budget & $6n+4$ calls, $+1$ if the destination is a state, plus a fixed allowance of 15; $n$ = cities to visit \\
Environment feedback & TravelPlanner \texttt{ReactReflectEnv}: prices one plan day per call and reports entity names it cannot resolve \\
Self-coded checks & executed in a sandbox without database or network access; 30\,s wall-clock timeout per execution \\
Verification & at most 5 rounds; at most 3 check revisions \\
Termination & both verification signals agree; resubmission of an earlier plan; episode wall-clock exhausted; rounds exhausted \\
Returned plan & top-scoring candidate across rounds \\
\bottomrule
\end{tabular}
\caption{Configuration of the agentic retrieval-and-repair harness (\texttt{Qwen-3.8-27B}, \texttt{test} split).}
\label{tab:agentic_config}
\end{minipage}\par

%% file: paradigm-algorithm.tex
\providecommand{\sat}{\mathrm{sat}}
\providecommand{\PASS}{\textsc{pass}}
\providecommand{\FAIL}{\textsc{fail}}
\providecommand{\TRIV}{\textsc{triv}}
\providecommand{\nd}[3]{\big\langle #1 \,\big|\, #2 \,\big|\, #3\big\rangle}

\noindent\begin{minipage}{\linewidth}
\rule{\linewidth}{0.8pt}\par\vspace{-2pt}
{\captionsetup{type=algorithm,labelfont=bf,labelsep=space,justification=justified,singlelinecheck=off,skip=2pt}
\captionof{algorithm}{Structured evaluation of a preference $p$ on plan $\mathcal{P}$, in the
predicate notation $\rho=(\tau,a,\mathrm{op},V,q)$ of Section~\ref{sec:prefertrip}.
Every function returns a result node $\nd{\mathrm{pass},s,\mathrm{triv}}{\Delta}{\mathcal{C}}$:
verdict, score, and triviality flag, paradigm-specific diagnostics $\Delta$, and child
nodes $\mathcal{C}$. Calls to \textsc{Eval} on child preferences place their nodes in
$\mathcal{C}$, so the returned tree mirrors $p$ down to each predicate, and any failure
can be traced to the predicate, tier, branch, day, group, or entity responsible.
$\sat(\rho,e)=\mathbf{1}[a(e)\,\mathrm{op}\,V]$; $E_\tau(\cdot)$ are the $\tau$-entities of
a plan or day; $\pi_i,s_i,\mathrm{triv}_i$ are the fields of node $r_i$; \PASS{}, \FAIL{},
\TRIV{} abbreviate $(1,1,0)$, $(0,0,0)$, $(1,1,1)$.}\label{alg:paradigm_eval}}
\vspace{-4pt}\rule{\linewidth}{0.4pt}
\end{minipage}\par
{\footnotesize\algrenewcommand\algorithmicindent{1.1em}%
\noindent\begin{minipage}{\linewidth}
\begin{algorithmic}
\Function{Eval}{$p,\mathcal{P}$}
  \State \Return \Call{Paradigm}{$p$}$(p,\mathcal{P})$ \Comment{dispatch on paradigm}
\EndFunction
\end{algorithmic}
\end{minipage}\par
\vspace{3pt}
\noindent\begin{minipage}{\linewidth}
\begin{algorithmic}
\Function{Atomic}{$\rho=(\tau,a,\mathrm{op},V,q),\ \mathcal{P}$}
  \State $E\gets E_\tau(\mathcal{P})$;\ \textbf{if} $E=\emptyset$ \textbf{return} $\nd{\FAIL}{\rho,0}{\emptyset}$
  \State $\sigma_e\gets\sat(\rho,e)$ for all $e\in E$
  \State $(\mathrm{pass},s)\gets
    \begin{cases}(\bigvee_e\sigma_e,\ \bigvee_e\sigma_e) & q=\exists\\
                 (\bigwedge_e\sigma_e,\ \mathrm{mean}_e\,\sigma_e) & q=\forall\end{cases}$
  \State \Return $\nd{\mathrm{pass},s,0}{\rho,|E|,\mathrm{mean}_e\sigma_e}{\emptyset}$
\EndFunction
\end{algorithmic}
\end{minipage}\par
\vspace{3pt}
\noindent\begin{minipage}{\linewidth}
\begin{algorithmic}
\Function{Composite}{$\circ,\ p_1..p_n,\ \mathcal{P}$}
  \State $r_i\gets$ \Call{Eval}{$p_i,\mathcal{P}$} for $i=1..n$
  \State $(\mathrm{pass},s)\gets
    \begin{cases}(\bigwedge_i\pi_i,\ \mathrm{mean}_i s_i) & \circ=\wedge\\
                 (\bigvee_i\pi_i,\ \max_i s_i) & \circ=\vee\\
                 (\neg\pi_1,\ 1-s_1) & \circ=\neg\end{cases}$
  \State \Return $\nd{\mathrm{pass},s,0}{\circ}{r_1..r_n}$
\EndFunction
\end{algorithmic}
\end{minipage}\par
\vspace{3pt}
\noindent\begin{minipage}{\linewidth}
\begin{algorithmic}
\Function{Conditional}{$p_c,p_\top,p_\bot,\ \mathcal{P}$}
  \State $r_c\gets$ \Call{Eval}{$p_c,\mathcal{P}$}
  \If{$\pi_c$} $r\gets$ \Call{Eval}{$p_\top,\mathcal{P}$}
  \ElsIf{$p_\bot$ given} $r\gets$ \Call{Eval}{$p_\bot,\mathcal{P}$}
  \Else\ \Return $\nd{\TRIV}{\pi_c}{r_c}$
  \EndIf
  \State \Return $\nd{\pi_r,s_r,\mathrm{triv}_r}{\pi_c,\text{branch}}{r_c,r}$
\EndFunction
\end{algorithmic}
\end{minipage}\par
\vspace{3pt}
\noindent\begin{minipage}{\linewidth}
\begin{algorithmic}
\Function{Lexicographic}{$p_1\succ\dots\succ p_n,\ \mathcal{P}$}
  \State $r_i\gets$ \Call{Eval}{$p_i,\mathcal{P}$} for $i=1..n$
  \State $s\gets\sum_i w_i s_i/\sum_i w_i$ \Comment{$w_i>\sum_{j>i}w_j$}
  \State \Return $\nd{\pi_1,s,0}{w}{r_1..r_n}$
\EndFunction
\end{algorithmic}
\end{minipage}\par
\vspace{3pt}
\noindent\begin{minipage}{\linewidth}
\begin{algorithmic}
\Function{Numeric}{$\tau,a,\gamma,\delta,[v_{l},v_{u}],\kappa,\ \mathcal{P}$}
  \State $v\gets\gamma(\{a(e)\}_{e\in E_\tau(\mathcal{P})})$;\ $x\gets\mathrm{clip}\big(\tfrac{v-v_{l}}{v_{u}-v_{l}}\big)$
  \State $s\gets x$ if $\delta=\max$ else $1-x$
  \State \Return $\nd{s\geq\kappa,\ s,\ 0}{v,[v_{l},v_{u}],\kappa}{\emptyset}$
\EndFunction
\end{algorithmic}
\end{minipage}\par
\vspace{3pt}
\noindent\begin{minipage}{\linewidth}
\begin{algorithmic}
\Function{Compensatory}{$\rho_I,\rho_F,\rho_C,\ \mathcal{P}$}
  \State $E\gets E_\tau(\mathcal{P})$;\ \textbf{if} $E=\emptyset$ \textbf{return} $\nd{\TRIV}{\cdot}{\emptyset}$
  \For{$e\in E$ on day $d$}
    \State $c_d\gets\exists e'{\in}E_{\tau'}(d).\,\sat(\rho_C,e')$ \Comment{compensated day}
    \State $\theta(e)\gets
      \begin{cases}1 & \sat(\rho_I,e)\\
                   \theta_c & \sat(\rho_F,e)\wedge c_d\\
                   \theta_u & \sat(\rho_F,e)\\ 0 & \text{otherwise}\end{cases}$
    \State $r_e\gets\nd{\theta(e)\geq\theta_c,\ \theta(e),\ 0}{a(e)}{\emptyset}$
  \EndFor
  \State \Return $\nd{\bigwedge_e\pi_e,\ \mathrm{mean}_e\theta(e),\ 0}{\text{level counts}}{\{r_e\}}$
\EndFunction
\end{algorithmic}
\end{minipage}\par
\vspace{3pt}
\noindent\begin{minipage}{\linewidth}
\begin{algorithmic}
\Function{Scoped}{$p,F,\ \mathcal{P}$}
  \State $\mathcal{P}_F\gets$ part of $\mathcal{P}$ selected by $F$
  \If{$\mathcal{P}_F=\emptyset$} \Return \TRIV{} (\FAIL{} if scope required)
  \EndIf
  \State $r\gets$ \Call{Eval}{$p,\mathcal{P}_F$}
  \State \Return $\nd{\pi_r,s_r,\mathrm{triv}_r}{|\mathcal{P}_F|}{r}$
\EndFunction
\end{algorithmic}
\end{minipage}\par
\vspace{3pt}
\noindent\begin{minipage}{\linewidth}
\begin{algorithmic}
\Function{Temporal}{$o,\rho_S,\rho_R,g,w,\ \mathcal{P}$}
  \For{each group $G$ of $\mathcal{P}$ under $g$}
    \State $S,R\gets$ positions in $G$ of events satisfying $\rho_S,\rho_R$
    \State $r_G\gets$ \Call{Single}{$o,G,S$} or \Call{Pair}{$o,S,R$}
  \EndFor
  \State \Return $\nd{\bigwedge_G\pi_G,\ \mathrm{mean}_G s_G,\ \bigvee_G\mathrm{triv}_G}{o}{\{r_G\}}$
\EndFunction
\end{algorithmic}
\end{minipage}\par
\vspace{3pt}
\noindent\begin{minipage}{\linewidth}
\begin{algorithmic}
\Function{Single}{$o,G,S$} \Comment{$\rho_S^{q}$: $\rho_S$ with quantifier $q$}
  \State \textbf{case} \texttt{sometime}: \Return \Call{Atomic}{$\rho_S^{\exists},G$}
  \State \textbf{case} \texttt{always}: $r_d\gets$ \Call{Atomic}{$\rho_S^{\exists},d$}, $d\in G$
  \State \textbf{case} \texttt{hold}: $r_d\gets$ \Call{Atomic}{$\rho_S^{\forall},d$}, $d\in$ window
  \State \textbf{case} \texttt{at most once}:
  \Statex \hspace{2.2em}\Return $\nd{|S|\leq1,\ \text{graded},\ |S|{=}0}{|S|}{\emptyset}$
  \State \textbf{case} \texttt{within}$(w)$:
  \Statex \hspace{2.2em}\Return $\nd{\min S<w,\ \text{graded},\ 0}{\min S}{\emptyset}$
  \State \Return $\nd{\bigwedge_d\pi_d,\ \mathrm{mean}_d s_d,\ 0}{\cdot}{\{r_d\}}$
\EndFunction
\end{algorithmic}
\end{minipage}\par
\vspace{3pt}
\noindent\begin{minipage}{\linewidth}
\begin{algorithmic}
\Function{Pair}{$o,S,R$}
  \If{$S=\emptyset$} \Return \TRIV
  \ElsIf{$R=\emptyset$} \Return \FAIL
  \EndIf
  \State \textbf{case} \texttt{before}: $\mathrm{ok}\gets\exists i{\in}S,j{\in}R.\ i<j$
  \State \textbf{case} \texttt{after}: $\mathrm{ok}\gets\exists i{\in}S,j{\in}R.\ i>j$
  \State \textbf{case} \texttt{always within}$(w)$:
  \Statex \hspace{2.2em}$\mathrm{ok}_i\gets\exists j{\in}R.\ i<j\leq i{+}w$ for each $i\in S$
  \State \Return $\nd{\text{all ok},\ \text{fraction ok},\ 0}{S,R}{\emptyset}$
\EndFunction
\end{algorithmic}
\end{minipage}\par
}
\vspace{-2pt}\noindent\rule{\linewidth}{0.4pt}\par\smallskip